%% file: arxiv.tex
\documentclass[10pt,twocolumn,letterpaper]{article}
\usepackage[pagenumbers]{cvpr}
\input{paper/common}
\def\confName{CVPR}
\def\confYear{2027}
\title{GRACE: Generalizable Reconstruction Across Cameras and Environments}
\author{%
Ximeng Li\textsuperscript{*} \quad
Zhiqiang Lou\textsuperscript{* \textdagger} \quad
Yihan Wang \quad Hualie Jiang \quad Rui Xu\\
Antigravity Tech, \quad Insta360\\
{\footnotesize
  Project Page:\ \url{https://antigravity-tech.github.io/GRACE/}
}
}
\hypersetup{pdfauthor={},pdftitle={GRACE: Generalizable Reconstruction Across Cameras and Environments}}
\makeatletter
\g@addto@macro\@maketitle{\input{paper/teaser}}
\makeatother
\begin{document}
\maketitle
\begingroup
\renewcommand{\thefootnote}{\fnsymbol{footnote}}
\footnotetext[1]{Equal contribution.}
\footnotetext[2]{Project leader.}
\endgroup
\input{paper/abstract}
\input{paper/introduction}
\input{paper/related_work}
\input{paper/method}

\input{paper/experiments}

\input{paper/conclusion}
\clearpage
\input{paper/llm_statement}
{\small
\bibliographystyle{ieeenat_fullname}
\bibliography{paper/references}
}
\clearpage
\appendix
\maketitlesupplementary
\setcounter{figure}{0}
\setcounter{table}{0}
\setcounter{equation}{0}
\setcounter{algorithm}{0}
\renewcommand{\thefigure}{S\arabic{figure}}
\renewcommand{\thetable}{S\arabic{table}}
\renewcommand{\thesection}{S\arabic{section}}
\renewcommand{\theequation}{S\arabic{equation}}
\renewcommand{\theHsection}{supp.\arabic{section}}
\renewcommand{\theHsubsection}{\theHsection.\arabic{subsection}}
\renewcommand{\theHfigure}{supp.\arabic{figure}}
\renewcommand{\theHtable}{supp.\arabic{table}}
\renewcommand{\theHequation}{supp.\arabic{equation}}
\providecommand{\theHalgorithm}{}
\renewcommand{\theHalgorithm}{supp.\arabic{algorithm}}
\input{paper/supplementary}
\end{document}

%% file: paper/common.tex
\makeatletter
\def\input@path{{paper/vendor/}}
\makeatother
\usepackage{graphicx}
\usepackage{amsmath,amssymb}
\usepackage{booktabs}
\usepackage{algorithm}
\usepackage{algpseudocode}
\usepackage{xcolor}
\usepackage{colortbl}
\definecolor{cvprblue}{rgb}{0.21,0.49,0.74}
\definecolor{pending}{rgb}{0.65,0.24,0.10}
\usepackage[pagebackref,breaklinks,colorlinks,allcolors=cvprblue]{hyperref}
\usepackage[capitalize]{cleveref}

\newcommand{\sketch}[1]{\IfFileExists{paper/figures/layouts/fig#1.tex}{\input{paper/figures/layouts/fig#1.tex}}{\includegraphics[width=\linewidth]{paper/figures/fig#1.pdf}}}

\usepackage{afterpage}

%% file: paper/teaser.tex
\par\noindent\begin{minipage}{\textwidth}
\centering
\includegraphics[width=\linewidth]{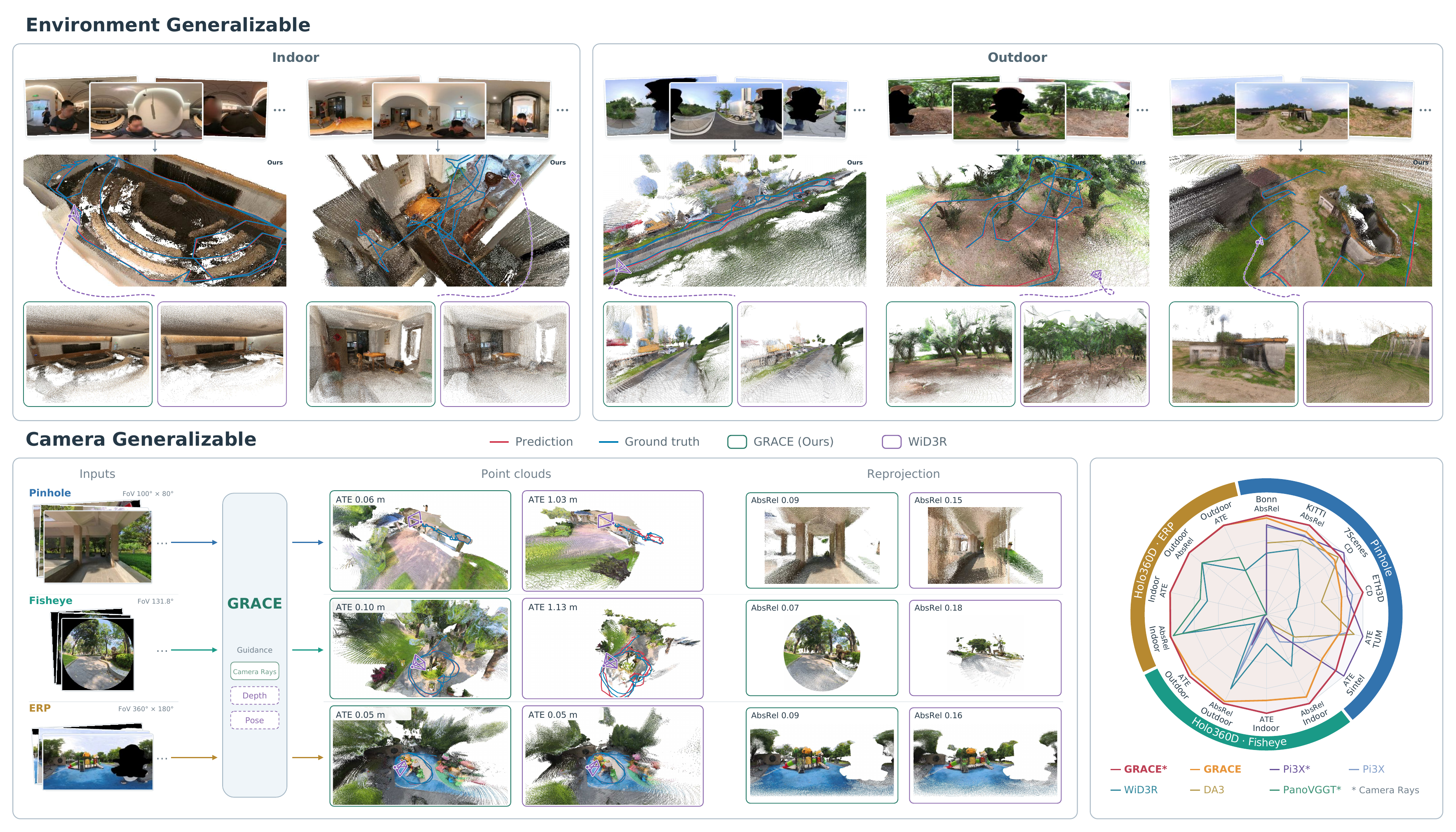}%
\captionof{figure}{GRACE reconstructs both indoor and outdoor scenes captured with pinhole, fisheye, and ERP cameras and remains stable in EXTREME HARD scenes. It provides full control over the output projection geometry through supplied camera rays, with optional implicit pose and depth guidance. Performance on each radar axis is normalized with best model at 1 $\times$ ; $^{*}$ denotes Camera Rays input.}
\label{fig:teaser}
\end{minipage}\par\vspace{8pt}

%% file: paper/abstract.tex
\begin{abstract}
Pinhole feed-forward reconstruction models have demonstrated strong generalization under favorable geometric observability conditions, but limited viewing coverage of complex environments often degrades performance. Wide-field-of-view cameras can help with broader observations, but extending pinhole models to these cameras across environments requires preserving reliable camera geometry. We identify three challenges: coupled errors in camera and scene geometry, shifts in geometric observability, and insufficient coverage of training camera configurations. We thus introduce GRACE, which enables reconstruction across cameras and environments through control of camera and training geometry. To make reconstruction follow the specified camera, GRACE injects ray embeddings before the decoder to guide scene geometry and uses the same rays to construct local point maps. During training, observability-aware sampling explicitly controls geometric conditions, reducing camera-specific undersampling of certain geometric patterns. Finally, covisibility-preserving cross-camera augmentation expands FoV coverage while retaining geometric solvability. Experiments demonstrate GRACE’s advantages on multi-camera benchmarks and extremely challenging real-world data.
\end{abstract}

%% file: paper/introduction.tex
\section{Introduction}
\label{sec:intro}

Feed-forward models such as DUSt3R~\cite{dust3r}, VGGT~\cite{vggt}, and Pi3~\cite{pi3} have demonstrated strong reconstruction and generalization with pinhole inputs. In complex environments, however, limited viewing coverage can leave insufficient geometric support for reliable reconstruction. Extending this capability to fisheye and panoramic imagery broadens viewing coverage, offering the potential for more complete and robust reconstruction. Recent works, including UniK3D~\cite{unik3d}, WiD3R~\cite{wid3r}, and PanoVGGT~\cite{panovggt}, have extended learned 3D reasoning to wide-field-of-view (wide-FoV) cameras. Yet these models can still fail in complex environments in the wild (Fig.~\ref{fig:teaser}), leaving generalizable reconstruction across cameras and environments unresolved.

Why do these methods still fail in complex environments even with wide-FoV inputs? One important factor is the reliability of camera geometry, encompassing both projection and pose. In the camera-generalization section of Fig.~\ref{fig:teaser}, WiD3R preserves the scene layout under equirectangular projection (ERP). Its pinhole and fisheye reconstructions, on the other hand, exhibit much larger geometric distortion despite comparable depth errors. This contrast highlights the importance of reliable camera geometry for reconstruction in the wild. In feed-forward models, camera geometry determines pixel-to-ray mappings, jointly visible scene regions, and the overlap, parallax, and view connectivity within each training sample, shaping how observations interact to recover depth. Generalization across environments therefore hinges on maintaining reliable camera geometry, and the key to maintaining such reliability is to transform the model's dependence on cameras from implicit data correlations into explicit, controllable geometric conditions. This shift requires rethinking how models infer geometry and what geometric conditions they encounter during training.

\begin{figure}[t]
\centering
\begingroup%
\setlength{\unitlength}{\dimexpr\linewidth/1000\relax}%
\begin{picture}(1000,650)%
  \put(0,0){%
    \includegraphics[
      width=1000\unitlength
    ]{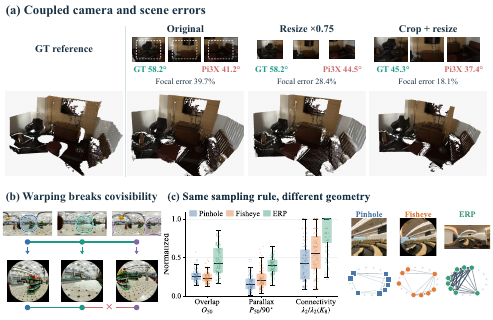}%
  }%
\end{picture}%
\endgroup%
\caption{\textbf{Three challenges in camera-generalizable reconstruction.} (a) Coupled camera and scene errors: projection errors under resizing and cropping distort scene geometry. (b) Loss of shared observations under independent cross-camera augmentation. (c) The same sampling rule produces different geometric observability distributions across camera models.}
\label{fig:challenges}
\end{figure}

A challenge in geometry inference arises when networks jointly estimate camera projection and scene geometry from shared features, coupling their estimation errors~\cite{pi3x,wid3r}. Under changes in image scale and framing, errors in the estimated intrinsics can be absorbed by scene geometry, producing seemingly consistent but deformed reconstructions (Fig.~\ref{fig:challenges}(a)). With wider FoVs, inconsistencies affect more ray directions and can lead to reconstruction failure. Input ray embeddings or joint ray prediction alone still leave output directions free to compensate for scene errors. Therefore, rays must guide scene inference and explicitly constrain local point directions.

Beyond a unified ray representation, reliable camera geometry depends on the geometric conditions encountered during training. Camera models and FoVs also alter the overlap, parallax, and connectivity that condition 3D reasoning. Consequently, even for the same scene and trajectory, identical sampling rules produce different distributions of geometric observability across camera models (Fig.~\ref{fig:challenges}(c)). For example, the broader ERP coverage favors densely connected clusters, revealing the risk of insufficient coverage of certain geometric conditions for particular camera models.

Limited wide-FoV training data further restrict the camera configurations available to the network. Cross-projection and FoV augmentation is therefore important for expanding this coverage. Yet independently augmenting individual frames can weaken or destroy their original covisibility (Fig.~\ref{fig:challenges}(b)), removing shared observations needed for learning scene geometry. Expanding the coverage of camera configurations must therefore preserve these geometric constraints.

To turn camera dependence into explicit geometric control, we introduce GRACE, a unified feed-forward model for reconstruction across cameras and environments. Predicted or calibrated rays are embedded before the decoder to guide cross-view attention, while an output skip connection reuses the same rays to construct local point maps from predicted radial distances. Under this paradigm, the decoder learns to organize scene geometry according to the specified projection, rather than adapting the projection to scene errors, thereby eliminating this error coupling during scene decoding. More accurate rays, in turn, provide better guidance for scene inference and more accurate local point directions. When calibrated rays are available, direction bias in the local point maps is eliminated entirely.

To control the geometric observability of training samples, we further propose Observability-Aware Covisibility Sampling (OACS). OACS generates connected candidate view sets within the feasible covisibility graph, then selects them using relative, interpretable objectives for overlap, parallax, connectivity, and sampling-tree depth. These objectives reduce camera-specific undersampling by controlling geometric observability, exposing the model to a broader range of geometric conditions for 3D reasoning.

Building on these sampled view sets, we develop covisibility-preserving cross-camera augmentation to broaden the coverage of camera configurations. We use footprints, the regions retained in the source observations, as a unified representation of candidate transformations across camera models. Pairwise compatibility matrices encode whether footprint pairs preserve sufficient shared observations, and dynamic programming jointly selects compatible candidates along the sampling tree. This broadens projection and FoV coverage while preserving the cross-view constraints needed to learn scene geometry.

On the unseen Holo360D~\cite{holo360d} benchmark, GRACE reduces ATE by 39--87\% and depth AbsRel by 14--50\% relative to WiD3R across camera models and environments. On public pinhole benchmarks, GRACE remains competitive with state-of-the-art pinhole models such as Pi3X~\cite{pi3x} and DA3~\cite{da3}. Qualitative results further demonstrate reliable camera and scene geometry across challenging real-world environments.

Our contributions are as follows:
\begin{itemize}
\item We introduce GRACE, a unified feed-forward model that uses rays to guide scene inference and control output projection for generalizable reconstruction across cameras and environments.
\item We propose OACS to reduce camera-specific undersampling of geometric conditions, using relative geometric observability targets to broaden the pose constraints encountered during training.
\item We develop covisibility-preserving cross-camera augmentation to improve generalization across camera configurations while retaining geometric constraints for scene inference.
\end{itemize}

%% file: paper/related_work.tex
\section{Related Work}

\subsection{Cross-Camera Feed-Forward Reconstruction}
DUSt3R~\cite{dust3r} and MASt3R~\cite{mast3r} connect geometry and correspondences through point-map prediction. Fast3R~\cite{fast3r}, VGGT~\cite{vggt}, and Pi3~\cite{pi3} extend feed-forward inference to joint cross-view reasoning, while FLARE~\cite{flare} and DA3~\cite{da3} further combine camera estimation with scene recovery. UniDepth~\cite{unidepth}, UniDepthV2~\cite{unidepthv2}, and UniK3D~\cite{unik3d} develop camera-aware representations for monocular 3D estimation. PanoVGGT~\cite{panovggt} adapts feed-forward reconstruction to panoramas through spherical positional encoding; WiD3R~\cite{wid3r} supports pinhole, fisheye, and panoramic inputs through ray representations and camera-category conditioning. GRACE focuses on reliable camera geometry across cameras and environments through explicit geometric control during inference and training.

\subsection{Camera Geometry Conditioning}
Calibration methods estimate camera parameters or dense viewing directions~\cite{perspectivefields,geocalib,anycalib}. Pi3X~\cite{pi3x} and MapAnything~\cite{mapanything} embed optional camera, depth, and pose inputs, while Rig3R~\cite{rig3r} encodes rig metadata and rays. Feature guidance alone does not enforce agreement between output point directions and supplied calibration. UniK3D~\cite{unik3d} constructs points along supplied rays in monocular estimation; WiD3R~\cite{wid3r} conditions radial prediction and constructs points using rays after cross-view interaction. CAM3R~\cite{cam3r} constructs two-view geometry from separately predicted ray directions and radial distances. Any3R~\cite{any3r} uses calibrated rays for angular positional encoding and radial reconstruction. GRACE injects predicted or calibrated rays before cross-view interaction to guide pose and scene inference, and reuses the same rays to constrain local point directions. Given calibration, these directions are fixed to the calibrated rays.

\subsection{View Sampling and Camera Augmentation}
Earlier multi-view stereo (MVS) networks form local view tuples using camera proximity or geometric overlap~\cite{simplerecon,mvsanywhere}. In feed-forward reconstruction, MapAnything~\cite{mapanything} samples connected view sets through random walks on scene-level covisibility graphs. The same sampling rule can yield different distributions of geometric observability across camera models, while GRACE's OACS uses relative targets to reduce camera-specific undersampling of geometric conditions.

Camera augmentation expands training camera configurations. DAC~\cite{dac} reprojects pinhole observations into ERP space with FoV alignment for monocular transfer. For feed-forward reconstruction, padding partial-FoV observations into full ERP images reduces valid observation density under a fixed input budget, while independent FoV changes weaken shared observations. GRACE jointly selects projection and FoV transformations to expand training camera configurations while preserving covisibility.

%% file: paper/method.tex
\section{Method}
\label{sec:method}

\begin{figure*}[t]
\centering
\includegraphics[width=\linewidth]{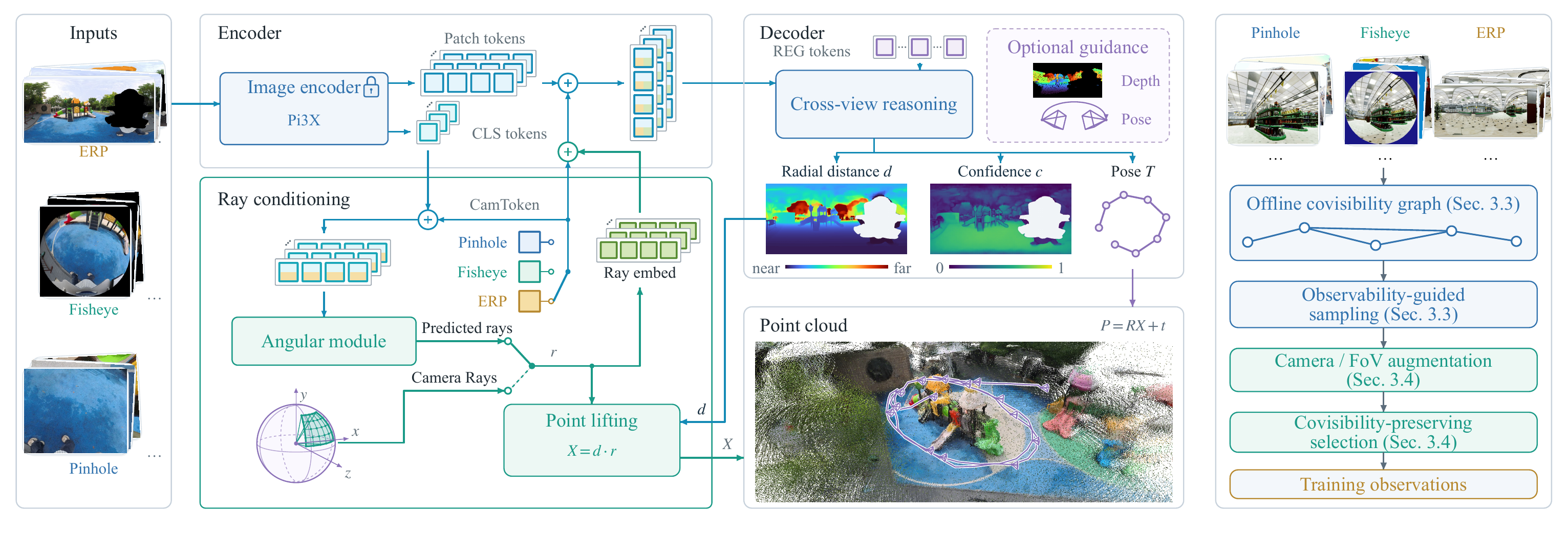}%
\caption{\textbf{GRACE architecture and training pipeline.} Left: A unified model processes pinhole, fisheye, and ERP images. Rays are either predicted by the Angular module or computed from supplied calibration. Their embeddings condition cross-view 3D reasoning, while the same rays are combined with predicted radial distances to construct local point maps. Optional depth and relative pose inputs provide additional guidance through implicit embeddings within the decoder. Right: Offline covisibility graphs are first built for each sequence using unified criteria. OACS then selects multi-view observations with controlled geometric observability from these graphs. The selected views undergo camera and FoV augmentation, followed by joint covisibility-preserving selection to form training samples with diverse camera configurations while retaining shared observations.}
\label{fig:architecture}
\end{figure*}

\subsection{Problem Formulation and Overview}

GRACE uses a unified feed-forward model for pinhole, fisheye, and equirectangular projection (ERP) cameras to jointly recover camera and scene geometry. Given $N$ images $\{I_i\}_{i=1}^{N}$ of the same scene, let $V_i$ denote the valid imaging region of view $i$. For each valid pixel $u\in V_i$, a unit ray $r_i(u)\in\mathbb S^2$ in local camera coordinates specifies its viewing direction, and radial distance $d_i(u)$ specifies the distance from the camera center to the scene point. The model also predicts confidence and a pose $T_i=(R_i,t_i)$ that maps each camera to a shared reconstruction coordinate system.

As shown in Fig.~\ref{fig:architecture}, early ray embeddings guide distance and pose estimation, while an output skip connection uses the same rays to construct local points (Sec.~\ref{sec:ray_conditioning}). During training, OACS selects view sets using relative geometric observability targets to reduce camera-specific undersampling of geometric conditions (Sec.~\ref{sec:sampling}). Covisibility-preserving augmentation then broadens the coverage of camera configurations while retaining shared observations (Sec.~\ref{sec:resolution_training}).

\subsection{Ray Conditioned Controllable Reconstruction}
\label{sec:ray_conditioning}

For wide-field observations, the mapping from pixel locations to 3D directions varies with projection and camera configuration. To make scene decoding follow the specified projection, we inject per-pixel ray maps before cross-view interaction in the decoder and reuse the same rays to construct local points. Specifically, GRACE builds on Pi3X~\cite{pi3x}, using a frozen image encoder to extract patch features $f_i$ and multi-layer CLS features $h_i$. Following the CamToken design of WiD3R~\cite{wid3r}, we add camera-type embeddings to both feature sets. An Angular module adapted from UniK3D~\cite{unik3d} then predicts unit rays from $h_i$; when calibration $\mathcal C_i$ is supplied, the corresponding projection model generates the rays directly. Both predicted and calibrated rays are encoded by $E_r$ and added to image features:

\begin{equation}
r_i=
\begin{cases}
\mathcal U(\mathcal C_i),&\text{calibrated},\\
\mathcal A(h_i),&\text{predicted},
\end{cases}
\qquad
\widetilde f_i=f_i+E_r(r_i).
\label{eq:conditioning}
\end{equation}

Here, $\mathcal U$ denotes calibrated unprojection, $\mathcal A$ is the Angular module, and $E_r$ encodes ray maps into patch-aligned features. The decoder jointly predicts radial distances, poses, and confidence from $\{\widetilde f_i\}$. At the output, a skip connection combines the same rays with predicted distances to construct local point maps, which are transformed using predicted poses to form a global point cloud:

\begin{equation}
X_i(u)=d_i(u)r_i(u),\qquad
P_i(u)=R_iX_i(u)+t_i.
\label{eq:points}
\end{equation}

With ray directions fixed, the decoder estimates radial distances and poses without changing the projection to compensate for scene errors. When calibration is provided, the rays guide 3D reasoning and fix local point directions exactly. We extend depth and pose guidance from Pi3X~\cite{pi3x} to wide-field cameras, with details provided in the supplement.

\begin{figure*}[t]
\centering
\begingroup%
\setlength{\unitlength}{\dimexpr\linewidth/1800\relax}%
\begin{picture}(1800,594)%
\put(0,0){\includegraphics[width=450\unitlength,height=594\unitlength]{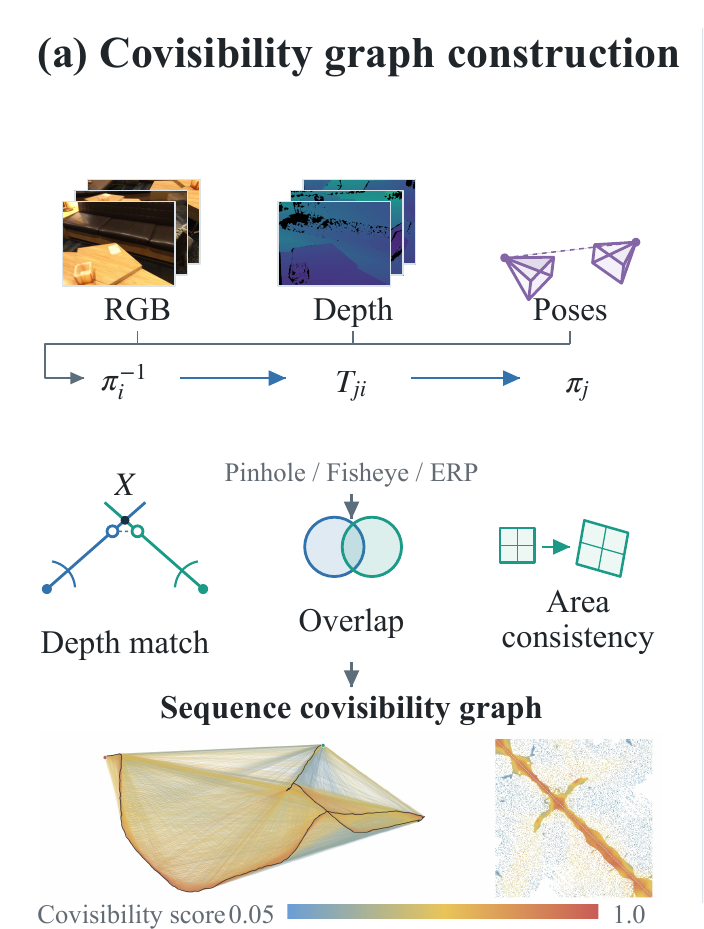}}%
\put(450,0){\includegraphics[width=700\unitlength,height=594\unitlength]{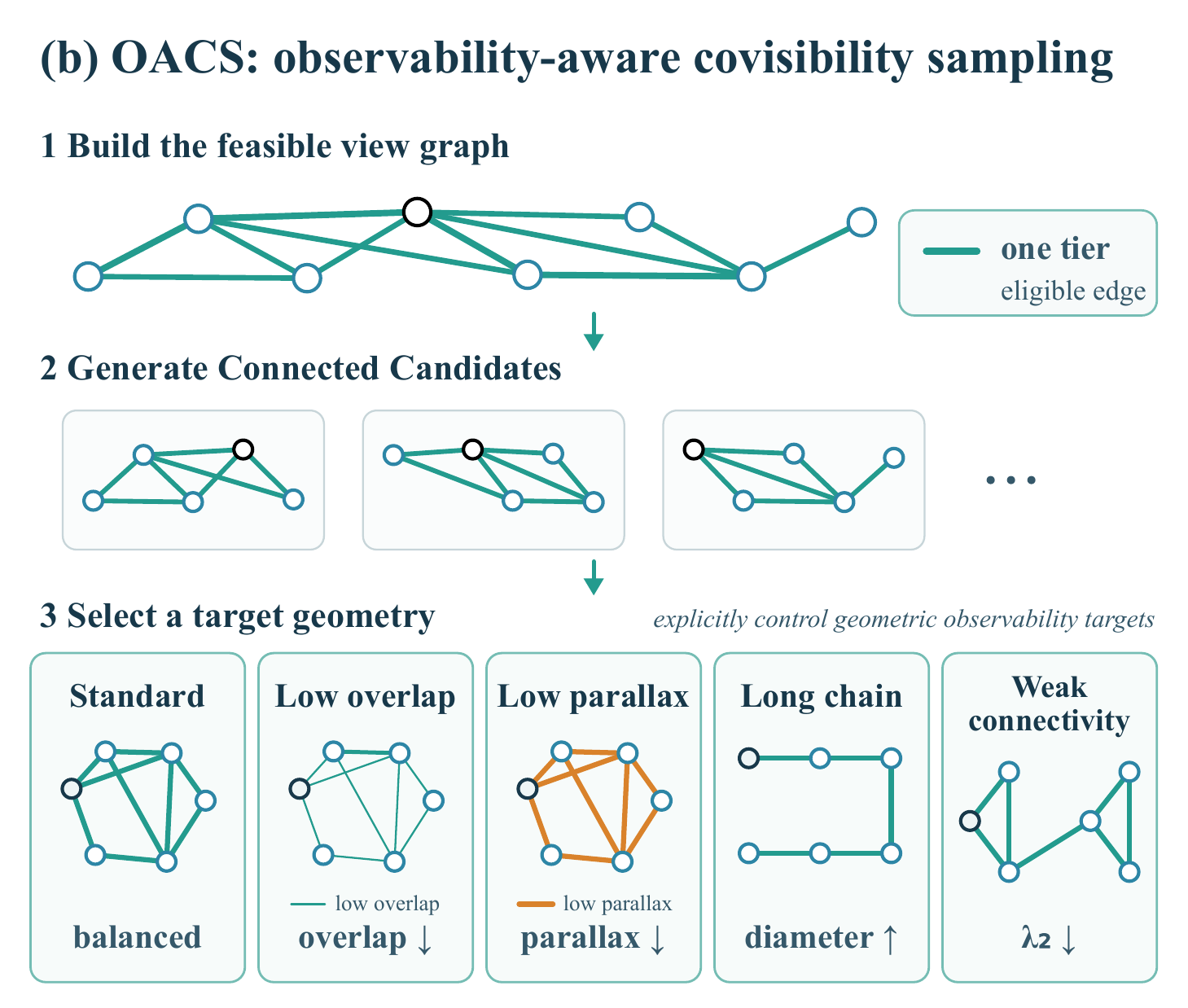}}%
\put(1150,0){\includegraphics[width=650\unitlength,height=594\unitlength]{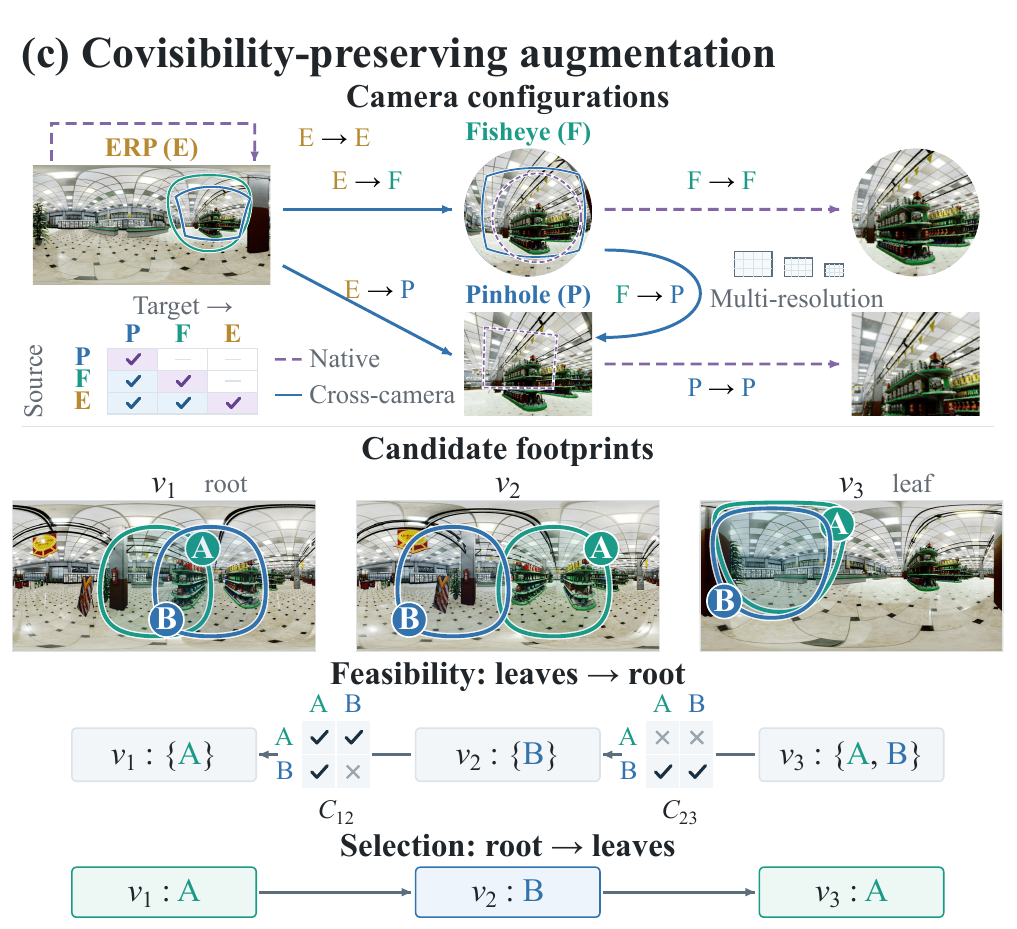}}%
\end{picture}%
\endgroup%
\caption{\textbf{Covisibility graph construction, observability-aware sampling, and covisibility-preserving augmentation.}
(a) A sequence-level covisibility graph for different camera modalities is constructed using depth consistency, overlap, and area consistency.
(b) Connected candidates are generated within the feasible graph and selected according to five complementary targets: balanced geometry, low overlap, low parallax, long-chain propagation, or weak connectivity.
(c) Native and cross-camera transformations diversify camera configurations and input scales. Online augmentation generates footprint candidates, propagates feasibility bottom-up through covisibility compatibility matrices, and selects a feasible assignment top-down.}
\label{fig:covis}
\end{figure*}

\subsection{OACS: Observability-Aware Covisibility Subgraph Sampling}
\label{sec:sampling}

\paragraph{Offline covisibility graph construction.}Reliable covisibility relations across camera modalities are first required for training. MapAnything~\cite{mapanything} precomputes frame-to-frame covisibility offline from depth and poses. Building on this, we evaluate frame pairs using depth consistency, overlap, and local area consistency (Fig.~\ref{fig:covis}(a)). Overlap measures the fraction of valid source samples passing the matching check, indicating shared scene coverage. Local area consistency checks the area change of corresponding neighborhoods under reprojection, suppressing spurious covisibility caused by large-FoV camera distortion. All three checks are applied in both directions to form bidirectional covisibility relations. Pinhole, fisheye, and ERP cameras thus share unified covisibility criteria under their native geometry.

\paragraph{OACS subgraph sampling.}Since the projection model and field of view jointly determine the feasible covisibility range of each camera, the same absolute thresholds on overlap, parallax, or topology do not provide equivalent supervision across camera types. We therefore propose OACS (Observability-Aware Covisibility Sampling), which generates connected candidates in a camera-specific feasible covisibility graph and controls their observability using relative targets (Fig.~\ref{fig:covis}(b)). This makes the geometry of training observations depend more on explicit objectives than on camera-specific statistical biases.

Given a target number of views $N$, a root frame, and a covisibility tier, OACS grows multiple connected candidates using the feasible edges of that tier and retains a sampling tree $\mathcal T$ for each candidate. It then measures overlap, parallax, graph diameter (or tree depth), and normalized connectivity $\lambda_2$. The covisibility graph ensures shared-observation support, while the OACS selector controls the target geometric properties.

OACS defines five complementary relative targets: \emph{standard} selects balanced geometric conditions; \emph{low-overlap} reduces the shared region; \emph{low-parallax} reduces parallax and triangulation strength; \emph{long-chain} increases graph diameter or propagation depth; and \emph{weak-connectivity} lowers $\lambda_2$. These targets are defined by relative rankings or quantiles within each camera and candidate pool. Candidates must still satisfy connectivity, bidirectional geometric support, and at least one informative edge. The selected sampling tree is used by the covisibility-preserving augmentation in the next section.

\input{paper/table1}

\subsection{Covisibility-preserving Augmentation}
\label{sec:resolution_training}

We apply native and cross-camera augmentation to vary projection, viewing direction, and FoV while preserving shared observations for geometry learning (Fig.~\ref{fig:covis}(c)). For each view $i$, we generate $J$ camera candidates $a_i^k$, indexed by $k$. A candidate's footprint is the region retained in the original observation. We partition each original observation into $G$ grid cells; $s_i^k(g)\in[0,1]$ denotes the fraction of cell $g$ covered by the footprint. For adjacent views $i,j$ on the sampling tree, a precomputed binary matrix $B_{i\to j}$ records grid correspondences: $B_{i\to j}(g,h)=1$ if cell $g$ in view $i$ corresponds to cell $h$ in view $j$.

Compatibility requires retaining correspondences after augmentation and covering sufficient covisible content, measured by retention $q$ and support $m$, respectively. For candidates $k$ of view $i$ and $l$ of view $j$, $q$ measures the fraction of source-footprint correspondences retained by the target footprint:
\begin{equation}
q_{i\to j}(k,l)=
\frac{\sum_{g,h}s_i^k(g)B_{i\to j}(g,h)s_j^l(h)}
{\sum_{g,h}s_i^k(g)B_{i\to j}(g,h)},
\label{eq:retention}
\end{equation}
while support $m$ sums footprint coverage fractions over source cells having correspondences in the other view. The support constraint ensures that a high retention ratio is backed by sufficient source coverage. We require $q\geq\tau$ and $m\geq\eta$ in both directions to maintain bidirectional covisibility. The compatibility matrix $C_{ij}$ has entry $C_{ij}(k,l)=1$ for pairs passing these checks.

Finally, dynamic programming jointly selects candidates on sampling tree $\mathcal T$ so that all edges connect compatible candidates. Let $F_i(k)$ indicate whether the subtree rooted at $i$ admits a compatible assignment when candidate $k$ is selected:
\begin{equation}
F_i(k)=\bigwedge_{j\in\operatorname{ch}(i)}\ \bigvee_l
\left(C_{ij}(k,l)\wedge F_j(l)\right).
\label{eq:dp}
\end{equation}
Here, $\operatorname{ch}(i)$ denotes the children of $i$, and all leaf candidates are subtree-feasible. We propagate feasibility from leaves to root, then select compatible, subtree-feasible candidates top-down from a feasible root. Selection takes $O(NJ^2)$ time, enabling online rendering of the selected candidates to produce training observations. We additionally vary input resolutions and aspect ratios and use Scaled RoPE~\cite{dinov3} for consistent representations across resolutions, as detailed in the supplement.

\subsection{Training Objectives}

We retain the geometric, relative-pose, and confidence supervision of Pi3X~\cite{pi3x}, and add a ray-supervision loss. The overall objective is

\begin{equation}
\mathcal L=
\lambda_g\mathcal L_{\rm geom}
+\lambda_p\mathcal L_{\rm pose}
+\lambda_c\mathcal L_{\rm conf}
+\mathcal L_{\rm ray}.
\label{eq:loss}
\end{equation}

Full loss definitions, reductions, and weights are provided in the supplementary material.

%% file: paper/table1.tex
\begin{table*}[!t]
\centering
\caption{\textbf{Reconstruction results on pinhole benchmarks.} All six method/input entries are ranked together; $^{*}$ marks calibrated-ray input. Point-cloud distances and ATE are in meters, except DTU point-cloud distances, which are in millimeters; RRA/RTA are percentages. GRACE uses the 300k-step checkpoint. Dark-to-light teal highlights the top three ranks, with ties sharing a shade.}
\label{tab:pinhole_benchmark}\label{tab:points}\label{tab:pose}\label{tab:depth}
\begingroup
\definecolor{pThreeFirst}{HTML}{71C0B5}
\definecolor{pThreeSecond}{HTML}{B1DDD6}
\definecolor{pThreeThird}{HTML}{E4F3F1}
\fontsize{7.0}{8.6}\selectfont\setlength{\tabcolsep}{3pt}\renewcommand{\arraystretch}{1.12}
\newcommand{\benchCell}[1]{\makebox[3em][c]{#1}}
\resizebox{\textwidth}{!}{%
\begin{tabular}{@{}l*{21}{c}c@{}}\toprule
 & \multicolumn{8}{c}{\textbf{Point cloud}} & \multicolumn{5}{c}{\textbf{Pose}} & \multicolumn{8}{c}{\textbf{Monocular depth}} & \\
\cmidrule(lr){2-9}\cmidrule(lr){10-14}\cmidrule(lr){15-22}
 & \multicolumn{2}{c}{7Scenes} & \multicolumn{2}{c}{NeuralRGBD} & \multicolumn{2}{c}{DTU} & \multicolumn{2}{c}{ETH3D} & ScanNet & Sintel & TUM & \multicolumn{2}{c}{RE10K ($15^\circ$)} & \multicolumn{2}{c}{NYUv2} & \multicolumn{2}{c}{Sintel} & \multicolumn{2}{c}{Bonn} & \multicolumn{2}{c}{KITTI} & \textbf{Overall} \\
\cmidrule(lr){2-3}\cmidrule(lr){4-5}\cmidrule(lr){6-7}\cmidrule(lr){8-9}\cmidrule(lr){10-10}\cmidrule(lr){11-11}\cmidrule(lr){12-12}\cmidrule(lr){13-14}\cmidrule(lr){15-16}\cmidrule(lr){17-18}\cmidrule(lr){19-20}\cmidrule(lr){21-22}
\textbf{Method} & \benchCell{Acc. $\downarrow$} & \benchCell{Comp. $\downarrow$} & \benchCell{Acc. $\downarrow$} & \benchCell{Comp. $\downarrow$} & \benchCell{Acc. $\downarrow$} & \benchCell{Comp. $\downarrow$} & \benchCell{Acc. $\downarrow$} & \benchCell{Comp. $\downarrow$} & \benchCell{ATE $\downarrow$} & \benchCell{ATE $\downarrow$} & \benchCell{ATE $\downarrow$} & \benchCell{RRA $\uparrow$} & \benchCell{RTA $\uparrow$} & \benchCell{AbsRel $\downarrow$} & \benchCell{$\delta_1$ $\uparrow$} & \benchCell{AbsRel $\downarrow$} & \benchCell{$\delta_1$ $\uparrow$} & \benchCell{AbsRel $\downarrow$} & \benchCell{$\delta_1$ $\uparrow$} & \benchCell{AbsRel $\downarrow$} & \benchCell{$\delta_1$ $\uparrow$} & \textbf{rank} $\downarrow$ \\\midrule
DA3-Giant-1.1 & \benchCell{0.062} & \cellcolor{pThreeSecond}\benchCell{0.074} & \cellcolor{pThreeThird}\benchCell{0.013} & \cellcolor{pThreeSecond}\benchCell{0.015} & \cellcolor{pThreeThird}\benchCell{1.308} & \cellcolor{pThreeFirst}\benchCell{1.648} & \benchCell{0.262} & \benchCell{0.319} & \benchCell{0.033} & \benchCell{0.147} & \cellcolor{pThreeSecond}\benchCell{0.011} & \cellcolor{pThreeThird}\benchCell{99.835} & \cellcolor{pThreeThird}\benchCell{93.598} & \benchCell{0.099} & \benchCell{0.893} & \cellcolor{pThreeFirst}\benchCell{0.326} & \benchCell{0.594} & \benchCell{0.054} & \benchCell{0.965} & \benchCell{0.076} & \benchCell{0.948} & \textbf{5} \\
WiD3R & \benchCell{0.099} & \benchCell{0.193} & \benchCell{0.057} & \benchCell{0.038} & \benchCell{5.737} & \benchCell{2.898} & \benchCell{0.508} & \benchCell{0.560} & \benchCell{0.078} & \benchCell{0.156} & \benchCell{0.045} & \benchCell{99.407} & \benchCell{82.108} & \benchCell{0.088} & \benchCell{0.915} & \benchCell{0.573} & \benchCell{0.571} & \benchCell{0.063} & \benchCell{0.964} & \benchCell{0.086} & \benchCell{0.938} & \textbf{6} \\
Pi3X & \cellcolor{pThreeThird}\benchCell{0.061} & \benchCell{0.089} & \cellcolor{pThreeFirst}\benchCell{0.011} & \cellcolor{pThreeFirst}\benchCell{0.014} & \cellcolor{pThreeSecond}\benchCell{1.246} & \cellcolor{pThreeThird}\benchCell{1.942} & \cellcolor{pThreeSecond}\benchCell{0.175} & \cellcolor{pThreeSecond}\benchCell{0.196} & \cellcolor{pThreeThird}\benchCell{0.030} & \benchCell{0.118} & \cellcolor{pThreeThird}\benchCell{0.012} & \cellcolor{pThreeFirst}\benchCell{99.858} & \benchCell{93.014} & \cellcolor{pThreeSecond}\benchCell{0.057} & \cellcolor{pThreeThird}\benchCell{0.954} & \benchCell{0.443} & \cellcolor{pThreeThird}\benchCell{0.614} & \benchCell{0.044} & \benchCell{0.981} & \cellcolor{pThreeThird}\benchCell{0.071} & \cellcolor{pThreeThird}\benchCell{0.955} & \cellcolor{pThreeThird}\textbf{3} \\
Pi3X$^{*}$ & \cellcolor{pThreeFirst}\benchCell{0.053} & \cellcolor{pThreeFirst}\benchCell{0.073} & \cellcolor{pThreeSecond}\benchCell{0.012} & \cellcolor{pThreeSecond}\benchCell{0.015} & \cellcolor{pThreeFirst}\benchCell{1.122} & \benchCell{2.006} & \cellcolor{pThreeThird}\benchCell{0.187} & \cellcolor{pThreeThird}\benchCell{0.208} & \cellcolor{pThreeFirst}\benchCell{0.029} & \cellcolor{pThreeFirst}\benchCell{0.054} & \cellcolor{pThreeFirst}\benchCell{0.010} & \benchCell{99.691} & \cellcolor{pThreeFirst}\benchCell{96.336} & \cellcolor{pThreeFirst}\benchCell{0.056} & \cellcolor{pThreeThird}\benchCell{0.954} & \benchCell{0.437} & \cellcolor{pThreeFirst}\benchCell{0.617} & \cellcolor{pThreeThird}\benchCell{0.043} & \cellcolor{pThreeFirst}\benchCell{0.982} & \benchCell{0.072} & \cellcolor{pThreeThird}\benchCell{0.955} & \cellcolor{pThreeSecond}\textbf{2} \\
\textbf{GRACE} & \cellcolor{pThreeThird}\benchCell{0.061} & \benchCell{0.082} & \benchCell{0.056} & \benchCell{0.033} & \benchCell{5.067} & \benchCell{3.097} & \benchCell{0.204} & \benchCell{0.221} & \benchCell{0.032} & \cellcolor{pThreeThird}\benchCell{0.075} & \benchCell{0.013} & \benchCell{99.832} & \benchCell{91.560} & \benchCell{0.059} & \cellcolor{pThreeFirst}\benchCell{0.956} & \cellcolor{pThreeThird}\benchCell{0.371} & \benchCell{0.611} & \cellcolor{pThreeSecond}\benchCell{0.040} & \cellcolor{pThreeFirst}\benchCell{0.982} & \cellcolor{pThreeSecond}\benchCell{0.068} & \cellcolor{pThreeSecond}\benchCell{0.959} & \textbf{4} \\
\textbf{GRACE}$^{*}$ & \cellcolor{pThreeSecond}\benchCell{0.058} & \cellcolor{pThreeThird}\benchCell{0.075} & \benchCell{0.024} & \benchCell{0.018} & \benchCell{1.603} & \cellcolor{pThreeSecond}\benchCell{1.891} & \cellcolor{pThreeFirst}\benchCell{0.151} & \cellcolor{pThreeFirst}\benchCell{0.180} & \cellcolor{pThreeFirst}\benchCell{0.029} & \cellcolor{pThreeSecond}\benchCell{0.060} & \cellcolor{pThreeThird}\benchCell{0.012} & \cellcolor{pThreeSecond}\benchCell{99.854} & \cellcolor{pThreeSecond}\benchCell{93.953} & \cellcolor{pThreeSecond}\benchCell{0.057} & \cellcolor{pThreeFirst}\benchCell{0.956} & \cellcolor{pThreeSecond}\benchCell{0.369} & \cellcolor{pThreeSecond}\benchCell{0.616} & \cellcolor{pThreeFirst}\benchCell{0.039} & \cellcolor{pThreeFirst}\benchCell{0.982} & \cellcolor{pThreeFirst}\benchCell{0.063} & \cellcolor{pThreeFirst}\benchCell{0.962} & \cellcolor{pThreeFirst}\textbf{1} \\
\bottomrule\end{tabular}}
\endgroup
\end{table*}

%% file: paper/experiments.tex
\section{Experiments}
\label{sec:experiments}
We evaluate GRACE across cameras and environments on the pinhole benchmark and Holo360D UniEval, measuring ray, pose, depth, and point-cloud accuracy and assessing the contribution of each component through ablations. We report image-only and calibrated-ray settings; depth and pose guidance are disabled.

\subsection{Datasets and Training Setup}

We jointly train on pinhole~\cite{scannet,megadepth,matrixcity,hypersim,arkitscenes,co3d,blendedmvs,taskonomy,omniworld}, fisheye~\cite{scenescript}, and ERP~\cite{tartanair,panovggt} multi-view data. The reconstruction network and Angular module are initialized from Pi3X~\cite{pi3x} and UniK3D~\cite{unik3d}, respectively. Data splits, sampling mixtures, input settings, and optimization details are provided in the supplementary material.

\afterpage{\input{paper/table4}}

\subsection{Pinhole Benchmark}

Following the task organization of Pi3~\cite{pi3}, we compare against Pi3X~\cite{pi3x}, DA3-Giant-1.1~\cite{da3}, and WiD3R~\cite{wid3r}. Table~\ref{tab:pinhole_benchmark} jointly reports point-cloud Acc./Comp. on 7Scenes, NeuralRGBD, DTU, and ETH3D; pose ATE on ScanNet, Sintel, and TUM and RRA@15/RTA@15 on RE10K; and monocular-depth AbsRel/$\delta_1$ on NYUv2, Sintel, Bonn, and KITTI. All six entries are ranked together, with supplied calibration marked by $^{*}$. Point clouds are aligned using Sim(3) and ICP, and monocular depth uses per-image median-scale alignment.

With image-only inputs, GRACE outperforms WiD3R across point-cloud, pose, and depth estimation (Table~\ref{tab:pinhole_benchmark}). Point-cloud accuracy and completeness errors decrease by up to $59.8\%$ and $60.5\%$, respectively. Trajectory ATE decreases by $51.9$--$71.1\%$ across ScanNet, Sintel, and TUM, while pose estimation remains comparable to Pi3X. We interpret WiD3R's pinhole results as reflecting weight shifts under mixed-camera training. In GRACE, both the model design and training strategy prioritize stability under mixed-camera training, helping the model benefit from wide-camera observations while preserving the pinhole geometric prior. On DTU and NeuralRGBD, the point-cloud differences from Pi3X are consistent with projection deviations from per-image ray prediction without cross-view constraints.

With calibrated rays, GRACE anchors reconstruction to known projection geometry, providing direct guidance for distance and pose inference. This benefit is reflected in the benchmark results, where GRACE ranks first overall among all six entries (Table~\ref{tab:pinhole_benchmark}). DTU accuracy error decreases from $5.067$ to $1.603$ mm, with improvements in NeuralRGBD and ETH3D surface reconstruction, RE10K pose estimation, and KITTI depth. Together, these results support the value of grounding geometric predictions in known projection geometry.

\subsection{Holo360D UniEval: Zero-shot Reconstruction across Cameras and Environments}
\label{sec:unieval}

\begin{figure*}[!t]
\includegraphics[width=\linewidth]{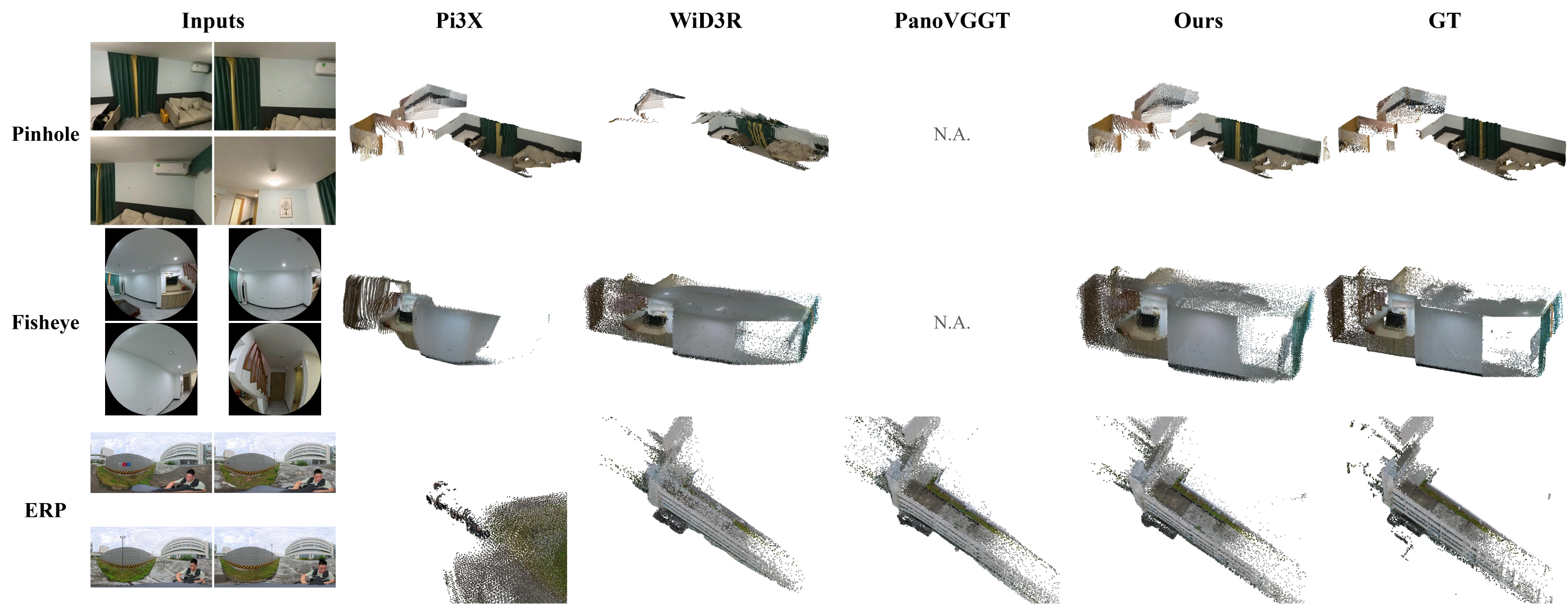}
\caption{\textbf{Qualitative reconstruction across camera models on Holo360D.} Rows show pinhole, fisheye, and ERP observations; columns show example images from the corresponding input windows, reconstructions from Pi3X, WiD3R, PanoVGGT, and GRACE, and the reference point cloud. PanoVGGT is evaluated only on ERP inputs. Predictions are aligned by a trajectory-based Sim(3) transformation and rendered using a shared reference viewpoint and crop. Indoor views use shared reference-derived height thresholds to remove the uppermost 30\% of points and reveal scene interiors.}
\label{fig:qualitative}
\end{figure*}

We evaluate zero-shot reconstruction on Holo360D~\cite{holo360d} for its indoor and outdoor coverage, ERP observations that support reprojection into diverse camera configurations, and accurate LiDAR geometry with dense mesh-derived depth. We use 12 indoor and 4 outdoor scenes from the official test split. We warp these ERP observations into fisheye, fixed-intrinsics pinhole, and per-frame-intrinsics pinhole views, with intrinsics varying across scenes and, in the last setting, across frames. For each camera type, we independently sample covisibility-connected sets of 20 views: five sets per indoor scene and ten per outdoor scene, totaling 400 sets. Radial depth uses one scale per set, and poses use within-set Sim(3) alignment. Fig.~\ref{fig:qualitative} qualitatively shows that GRACE preserves coherent scene geometry across camera models; Table~\ref{tab:unieval} reports ray, depth, and pose metrics separately for indoor and outdoor scenes. Further details and more reconstruction results are provided in the supplementary material.

On fisheye inputs, image-only GRACE improves both projection and pose estimation relative to WiD3R. Indoor and outdoor ray-angle errors decrease by $59.4\%$ and $81.3\%$, while ATE decreases by $65.7\%$ and $84.4\%$, respectively, with lower RPE-R and depth AbsRel (Table~\ref{tab:unieval}). The joint gains in direction, pose, and depth recovery support reliable camera geometry as a basis for reconstruction in unseen environments, with especially large ray and trajectory gains outdoors.

For ERP, GRACE's image-only and calibrated-ray results are nearly identical. Compared with the panorama-specialized PanoVGGT, image-only GRACE reduces ATE by $31.1\%$ indoors and $36.0\%$ outdoors, while also achieving lower RPE-R and depth AbsRel. These results support the effectiveness of our unified design, which accommodates complex camera geometries while also delivering strong reconstruction accuracy under a fixed projection.

Per-frame pinhole intrinsics change the projection and visible region across views, testing generalization to changing camera configurations. Relative to Pi3X, image-only GRACE reduces indoor and outdoor ATE by $56.3\%$ and $73.3\%$, with lower RPE-R and depth AbsRel. These results demonstrate reliable pose and scene estimation as projection geometry changes. Calibrated rays further improve depth and pose in both fixed- and per-frame-intrinsics settings, showing how known projection geometry benefits geometric inference in unseen environments.

\subsection{Ablations and Mechanism Analysis}
\label{sec:ablation}

Table~\ref{tab:ablation} evaluates three components at 60k training steps. A0 is the full model; A1 removes covisibility-preserving camera augmentation, and A2 replaces observability-aware camera sampling (OACS) with uniform sampling over each camera's feasible covisibility graph. A3 replaces early ray conditioning with output-side ray conditioning. $^{*}$ denotes variants that take calibrated camera rays as input.

\paragraph{Early ray conditioning.}Output-side conditioning constrains local point directions after inference. Early conditioning also lets rays guide distance and pose estimation during cross-view interaction. With calibrated rays, A0$^{*}$ reduces pinhole and fisheye ATE by 13.1\% and 5.3\% relative to A3$^{*}$, with lower depth AbsRel. Comparing A0 with A0$^{*}$ further shows that more accurate rays improve pinhole and fisheye depth and pose estimation. Thus, early conditioning allows specified camera rays to guide scene geometry and translates improved ray accuracy into better reconstruction.

\begin{figure}[!ht]
    \centering

    \includegraphics[
        width=\linewidth
    ]{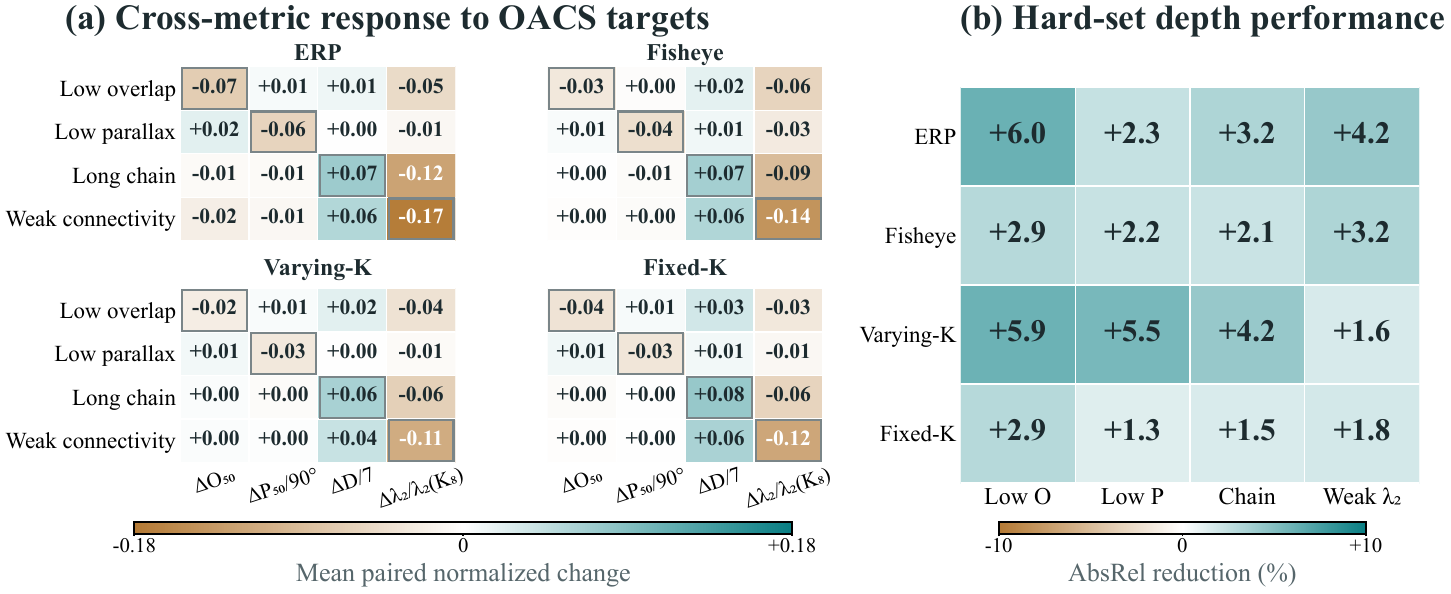}
\caption{\textbf{Cross-metric response and depth performance of OACS.}
     (a) reports the mean normalized change for each target relative to the standard target under the same candidate pool. Grey outlines mark  controlled dimensions. (b) reports AbsRel reduction against A2 on GT-defined difficult subsets.}
\label{fig:sampling_evidence}
\end{figure}

\paragraph{Observability-aware sampling.}Pinhole cameras have limited FoV, while weak texture and occlusion further restrict usable correspondences, yielding local scene graphs with varying geometric observability. OACS varies observation geometry within each camera's feasible covisibility graph, reducing camera-specific undersampling and improving robustness. Relative to A2, A0 reduces pinhole ATE and RPE-R by 18.6\% and 13.6\%, with lower depth AbsRel. Fig.~\ref{fig:sampling_evidence} (a) shows the signed cross-metric responses of OACS targets across four camera models. Responses are mostly localized to the targeted dimensions, while off-diagonal entries reveal limited but structured coupling; the hard-set evaluation in Fig.~\ref{fig:sampling_evidence} (b) further shows AbsRel improvements across challenging conditions. 

\input{paper/table6}

\paragraph{Covisibility-preserving camera augmentation.}The augmentation broadens projection and FoV coverage while preserving shared observations for geometric supervision. Relative to A1, A0 reduces fisheye ray-angle error and ATE by 90.7\% and 90.9\%, demonstrating improved ray estimation and reconstruction across camera configurations. A1's lower ERP errors at 60k are consistent with faster convergence from concentrated supervision of ERP's fixed spherical ray distribution.

%% file: paper/table4.tex
\begin{table}[!t]
\centering
\caption{\textbf{Zero-shot evaluation on Holo360D.} Indoor and outdoor results are reported separately, with equal weighting of scenes within each split. $\theta_r$ is ray-angle error, ATE is in meters, and RPE-R and $\theta_r$ are in degrees. $^{*}$ marks calibrated-ray input. Best values are bold.}
\label{tab:unieval}
\begingroup\footnotesize\setlength{\tabcolsep}{3pt}\renewcommand{\arraystretch}{1.06}
\newcommand{\holoPair}[3]{\makebox[#1][c]{#2}\hspace{1.2pt}/\hspace{1.2pt}\makebox[#1][c]{#3}}
\resizebox{\columnwidth}{!}{%
\begin{tabular}{@{}lccccc@{}}\toprule
 & \multicolumn{5}{c}{\textbf{Indoor / Outdoor}}\\
\cmidrule(lr){2-6}
Method & AbsRel$\downarrow$ & $\delta_1\uparrow$ & ATE$\downarrow$ & RPE-R$\downarrow$ & $\theta_r\downarrow$\\\midrule
\multicolumn{6}{@{}l}{\textbf{Fixed Pinhole}}\\
DA3-Giant-1.1 & \holoPair{2.25em}{0.108}{0.144} & \holoPair{2.25em}{0.927}{0.891} & \holoPair{2.25em}{0.116}{0.453} & \holoPair{2.75em}{2.989}{3.229} & \holoPair{2.75em}{5.672}{6.062} \\
WiD3R & \holoPair{2.25em}{0.109}{0.147} & \holoPair{2.25em}{0.927}{0.884} & \holoPair{2.25em}{0.280}{1.002} & \holoPair{2.75em}{7.743}{7.068} & \holoPair{2.75em}{11.187}{11.986} \\
Pi3X & \holoPair{2.25em}{0.086}{0.117} & \holoPair{2.25em}{0.949}{0.949} & \holoPair{2.25em}{0.140}{0.333} & \holoPair{2.75em}{2.919}{2.927} & \holoPair{2.75em}{5.557}{5.518} \\
Pi3X$^*$ & \holoPair{2.25em}{0.083}{0.116} & \holoPair{2.25em}{0.949}{0.950} & \holoPair{2.25em}{0.114}{0.365} & \holoPair{2.75em}{2.775}{2.893} & \holoPair{2.75em}{\textbf{5.385}}{\textbf{5.303}} \\
\textbf{GRACE} & \holoPair{2.25em}{0.081}{0.093} & \holoPair{2.25em}{0.953}{0.952} & \holoPair{2.25em}{0.109}{0.282} & \holoPair{2.75em}{2.609}{2.326} & \holoPair{2.75em}{7.764}{6.045} \\
\textbf{GRACE}$^*$ & \holoPair{2.25em}{\textbf{0.070}}{\textbf{0.089}} & \holoPair{2.25em}{\textbf{0.958}}{\textbf{0.953}} & \holoPair{2.25em}{\textbf{0.076}}{\textbf{0.151}} & \holoPair{2.75em}{\textbf{2.003}}{\textbf{1.923}} & -- \\
\midrule
\multicolumn{6}{@{}l}{\textbf{Per-frame Pinhole}}\\
DA3-Giant-1.1 & \holoPair{2.25em}{0.129}{0.145} & \holoPair{2.25em}{0.872}{0.844} & \holoPair{2.25em}{0.307}{1.060} & \holoPair{2.75em}{7.873}{8.210} & \holoPair{2.75em}{6.959}{7.243} \\
WiD3R & \holoPair{2.25em}{0.138}{0.155} & \holoPair{2.25em}{0.855}{0.823} & \holoPair{2.25em}{0.683}{1.909} & \holoPair{2.75em}{13.047}{15.410} & \holoPair{2.75em}{11.428}{11.742} \\
Pi3X & \holoPair{2.25em}{0.102}{0.110} & \holoPair{2.25em}{0.930}{0.936} & \holoPair{2.25em}{0.285}{0.964} & \holoPair{2.75em}{7.064}{7.312} & \holoPair{2.75em}{6.257}{7.414} \\
Pi3X$^*$ & \holoPair{2.25em}{0.086}{0.101} & \holoPair{2.25em}{0.937}{0.946} & \holoPair{2.25em}{0.212}{0.627} & \holoPair{2.75em}{7.167}{7.784} & \holoPair{2.75em}{\textbf{5.708}}{\textbf{5.626}} \\
\textbf{GRACE} & \holoPair{2.25em}{0.072}{0.077} & \holoPair{2.25em}{0.952}{0.952} & \holoPair{2.25em}{0.125}{0.257} & \holoPair{2.75em}{4.060}{3.710} & \holoPair{2.75em}{6.890}{6.246} \\
\textbf{GRACE}$^*$ & \holoPair{2.25em}{\textbf{0.066}}{\textbf{0.076}} & \holoPair{2.25em}{\textbf{0.957}}{\textbf{0.954}} & \holoPair{2.25em}{\textbf{0.095}}{\textbf{0.211}} & \holoPair{2.75em}{\textbf{3.487}}{\textbf{3.235}} & -- \\
\midrule
\multicolumn{6}{@{}l}{\textbf{Fisheye}}\\
DA3-Giant-1.1 & \holoPair{2.25em}{0.419}{0.514} & \holoPair{2.25em}{0.419}{0.431} & \holoPair{2.25em}{1.133}{2.217} & \holoPair{2.75em}{47.470}{24.355} & \holoPair{2.75em}{26.103}{22.235} \\
WiD3R & \holoPair{2.25em}{0.081}{0.171} & \holoPair{2.25em}{0.948}{0.843} & \holoPair{2.25em}{0.143}{0.680} & \holoPair{2.75em}{3.900}{5.175} & \holoPair{2.75em}{8.055}{9.936} \\
\textbf{GRACE} & \holoPair{2.25em}{0.051}{0.146} & \holoPair{2.25em}{0.967}{0.945} & \holoPair{2.25em}{0.049}{0.106} & \holoPair{2.75em}{1.220}{0.777} & \holoPair{2.75em}{\textbf{3.272}}{\textbf{1.854}} \\
\textbf{GRACE}$^*$ & \holoPair{2.25em}{\textbf{0.047}}{\textbf{0.143}} & \holoPair{2.25em}{\textbf{0.972}}{\textbf{0.946}} & \holoPair{2.25em}{\textbf{0.043}}{\textbf{0.102}} & \holoPair{2.75em}{\textbf{1.136}}{\textbf{0.737}} & -- \\
\midrule
\multicolumn{6}{@{}l}{\textbf{ERP}}\\
DA3-Giant-1.1 & \holoPair{2.25em}{0.423}{0.271} & \holoPair{2.25em}{0.494}{0.581} & \holoPair{2.25em}{1.061}{3.748} & \holoPair{2.75em}{24.355}{2.763} & \holoPair{2.75em}{55.658}{67.458} \\
WiD3R & \holoPair{2.25em}{0.059}{0.125} & \holoPair{2.25em}{0.952}{0.853} & \holoPair{2.25em}{0.031}{0.188} & \holoPair{2.75em}{0.589}{0.558} & \holoPair{2.75em}{0.693}{0.593} \\
PanoVGGT$^*$ & \holoPair{2.25em}{0.053}{0.125} & \holoPair{2.25em}{0.955}{0.920} & \holoPair{2.25em}{0.028}{0.145} & \holoPair{2.75em}{0.579}{0.399} & -- \\
\textbf{GRACE} & \holoPair{2.25em}{\textbf{0.051}}{\textbf{0.104}} & \holoPair{2.25em}{\textbf{0.967}}{\textbf{0.927}} & \holoPair{2.25em}{\textbf{0.019}}{\textbf{0.093}} & \holoPair{2.75em}{\textbf{0.028}}{\textbf{0.035}} & \holoPair{2.75em}{\textbf{0.259}}{\textbf{0.113}} \\
\textbf{GRACE}$^*$ & \holoPair{2.25em}{0.052}{\textbf{0.104}} & \holoPair{2.25em}{\textbf{0.967}}{\textbf{0.927}} & \holoPair{2.25em}{\textbf{0.019}}{\textbf{0.093}} & \holoPair{2.75em}{\textbf{0.028}}{\textbf{0.035}} & -- \\
\bottomrule
\end{tabular}}
\endgroup
\par\smallskip\begin{minipage}{\columnwidth}\scriptsize
$^*$: known rays (external calibrated-ray for Pi3X/GRACE; fixed ERP geometry for PanoVGGT). --: ray prediction not scored. Pi3X$^*$ retains predicted-ray scores.
\end{minipage}
\end{table}

%% file: paper/table6.tex
\begin{table}[!t]
\centering
\caption{\textbf{Module ablations.} E/L denote early/output-side ray conditioning, A denotes covisibility-preserving camera augmentation, and O denotes OACS sampling. All configurations are trained for 60k steps; $^{*}$ marks calibrated-ray input. Complete results and aggregation settings are provided in the supplementary material.}
\label{tab:ablation}
\begingroup\color{black}
\scriptsize\setlength{\tabcolsep}{3.5pt}\renewcommand{\arraystretch}{1.12}
\newcommand{\ablationCell}[1]{\makebox[3em][c]{#1}}
\resizebox{\columnwidth}{!}{%
\begin{tabular}{@{}l*{12}{c}}\toprule
 & \multicolumn{4}{c}{Pinhole} & \multicolumn{4}{c}{Fisheye} & \multicolumn{4}{c}{ERP} \\
\cmidrule(lr){2-5}\cmidrule(lr){6-9}\cmidrule(lr){10-13}
Config. & \ablationCell{ATE $\downarrow$} & \ablationCell{RPE-R $\downarrow$} & \ablationCell{AbsRel $\downarrow$} & \ablationCell{Ray $\downarrow$} & \ablationCell{ATE $\downarrow$} & \ablationCell{RPE-R $\downarrow$} & \ablationCell{AbsRel $\downarrow$} & \ablationCell{Ray $\downarrow$} & \ablationCell{ATE $\downarrow$} & \ablationCell{RPE-R $\downarrow$} & \ablationCell{AbsRel $\downarrow$} & \ablationCell{Ray $\downarrow$} \\
 & \ablationCell{(m)} & \ablationCell{(${}^\circ$)} & \ablationCell{} & \ablationCell{(${}^\circ$)} & \ablationCell{(m)} & \ablationCell{(${}^\circ$)} & \ablationCell{} & \ablationCell{(${}^\circ$)} & \ablationCell{(m)} & \ablationCell{(${}^\circ$)} & \ablationCell{} & \ablationCell{(${}^\circ$)} \\\midrule
\textbf{A0(E+A+O)} & \ablationCell{\textbf{0.194}} & \ablationCell{4.275} & \ablationCell{\textbf{0.082}} & \ablationCell{\textbf{7.013}} & \ablationCell{\textbf{0.086}} & \ablationCell{\textbf{1.077}} & \ablationCell{\textbf{0.095}} & \ablationCell{\textbf{2.755}} & \ablationCell{0.080} & \ablationCell{0.108} & \ablationCell{0.084} & \ablationCell{1.481} \\
A1(E+O) & \ablationCell{0.295} & \ablationCell{\textbf{3.940}} & \ablationCell{0.090} & \ablationCell{7.214} & \ablationCell{0.944} & \ablationCell{11.703} & \ablationCell{0.134} & \ablationCell{29.471} & \ablationCell{0.073} & \ablationCell{\textbf{0.082}} & \ablationCell{\textbf{0.082}} & \ablationCell{\textbf{1.290}} \\
A2(E+A) & \ablationCell{0.238} & \ablationCell{4.948} & \ablationCell{0.084} & \ablationCell{7.070} & \ablationCell{0.087} & \ablationCell{1.112} & \ablationCell{0.097} & \ablationCell{2.801} & \ablationCell{\textbf{0.071}} & \ablationCell{0.105} & \ablationCell{0.087} & \ablationCell{1.532} \\
\midrule
\textbf{A0(E+A+O)}$^{*}$ & \ablationCell{\textbf{0.182}} & \ablationCell{\textbf{4.103}} & \ablationCell{\textbf{0.080}} & \ablationCell{---} & \ablationCell{\textbf{0.083}} & \ablationCell{\textbf{1.038}} & \ablationCell{\textbf{0.094}} & \ablationCell{---} & \ablationCell{\textbf{0.079}} & \ablationCell{0.107} & \ablationCell{\textbf{0.084}} & \ablationCell{---} \\
A3(L+A+O)$^{*}$ & \ablationCell{0.210} & \ablationCell{4.161} & \ablationCell{0.084} & \ablationCell{---} & \ablationCell{0.088} & \ablationCell{1.039} & \ablationCell{0.096} & \ablationCell{---} & \ablationCell{0.082} & \ablationCell{\textbf{0.105}} & \ablationCell{0.085} & \ablationCell{---} \\
\bottomrule\end{tabular}}
\endgroup
\end{table}

%% file: paper/conclusion.tex
\section{Conclusion}
We present GRACE for generalizable feed-forward reconstruction across cameras and environments. GRACE makes camera geometry explicit: rays guide distance and pose inference and determine local point directions. OACS reduces camera-specific undersampling of geometric conditions, while covisibility-preserving augmentation broadens camera configurations and retains shared observations. Experiments show improved ray, pose, and depth estimation across cameras on unseen Holo360D scenes, as well as stable reconstruction in challenging real-world scenes. These results highlight GRACE’s ability to achieve generalizable reconstruction across cameras and environments through reliable camera geometry.

%% file: paper/llm_statement.tex
\section*{LLM Usage Statement}
OpenAI Codex was used to assist with research planning, manuscript drafting and language editing, preparation of figures and tables, implementation of data, evaluation and training scripts. The authors directed and reviewed these contributions and retain responsibility for the methods, experiments, reported results, and final manuscript.

%% file: paper/supplementary.tex
\raggedbottom
\renewcommand{\topfraction}{0.95}
\renewcommand{\bottomfraction}{0.90}
\renewcommand{\textfraction}{0.05}
\renewcommand{\floatpagefraction}{0.80}
\renewcommand{\dbltopfraction}{0.95}
\renewcommand{\dblfloatpagefraction}{0.80}
\setlength{\textfloatsep}{10pt plus 2pt minus 2pt}
\setlength{\dbltextfloatsep}{10pt plus 2pt minus 2pt}
\setlength{\floatsep}{8pt plus 2pt minus 2pt}
\setlength{\dblfloatsep}{8pt plus 2pt minus 2pt}
\section*{Limitations}
GRACE makes camera geometry explicit in reconstruction, but this treatment remains incomplete across the pipeline. Supplied rays determine local point directions, whereas optional depth and pose inputs provide soft guidance. When calibration is unavailable, ray-guided inference further depends on the accuracy of per-image ray estimates. At the feature level, the shared image encoder does not explicitly compensate for camera-specific distortions. These limitations suggest directions for future work.

\section{Network and Training Details}

\subsection{Image Features and Camera Conditions}

GRACE uses the DINOv2~\cite{dinov2} ViT-L/14 image encoder from Pi3X~\cite{pi3x}, with a patch stride of 14 and a feature dimension of 1024. We extract CLS features from layers 6, 12, 18, and 23 using zero-based indexing, and project each layer independently to 512 dimensions as input to Angular. The final-layer patch features enter the multi-view reconstruction network. Camera-type embeddings follow the CamToken design of WiD3R~\cite{wid3r} and are added to both the CLS features and the final-layer patch features before the linear projections, indicating pinhole, fisheye, or ERP modality.

Angular is initialized from UniK3D~\cite{unik3d} and predicts unit rays before the main multi-view interaction. With supplied calibration, the corresponding projection model instead generates a three-channel unit-ray map at the image resolution. Both ray sources share an embedding layer with stride 14; the resulting tokens are added to the visual features at the same feature dimension. The CamToken vectors and the weights and biases of the ray embedding layer are initialized to zero. Rays are detached in the embedding branch, so conditioning distance and pose estimation does not update the ray predictor through this branch. Angular continues to receive gradients from ray supervision and point maps constructed along the rays.

The distance head outputs a single-channel log distance, which is mapped to a positive radial distance by exponentiation and multiplied by the unit rays to construct local point maps. Pose and confidence retain separate prediction branches. The final pose prediction layer and pose loss use double precision to improve numerical stability in rotation computations. All input transformations are applied consistently to images, rays, and their valid domains, so the specified camera directions correspond to the transformed pixels.

\subsection{Initialization and Optimization}

The reconstruction network is initialized from Pi3X, and Angular from UniK3D. Training freezes the parameters of the image encoder and confidence branch while optimizing multi-view interaction, distance and pose prediction, and camera-conditioning modules. We train for 300k steps on four H100 GPUs using AdamW and a OneCycle learning-rate schedule, with warmup over the first 10\% of steps followed by cosine decay. Angular, the CLS linear adapters, and the remaining trainable parameters use different peak learning rates, as listed in Table~\ref{tab:training}.

Training selects predicted rays with probability 0.85 and calibrated rays with probability 0.15, allowing both camera conditions to participate in learning through the same interface. Depth and pose guidance implementation and examples are described in a later supplementary section.

\begin{table}[!tbp]
\centering
\caption{\textbf{Training settings.} Network initialization, frozen modules, optimization parameters, and ray-condition sampling.}
\label{tab:training}
\footnotesize\setlength{\tabcolsep}{3pt}\renewcommand{\arraystretch}{1.10}
\begin{tabular}{@{}p{.43\columnwidth}p{.53\columnwidth}@{}}\toprule
Setting & Value \\
\midrule
Reconstruction / Angular initialization & Pi3X / UniK3D \\
Frozen parameters & Image encoder and confidence branch \\
Hardware and training steps & 4 $\times$ H100; 300k steps \\
Optimizer and weight decay & AdamW; 0.05, with no decay for biases or one-dimensional parameters \\
Peak LR: Angular & $5\times10^{-6}$ \\
Peak LR: CLS adapters & $5\times10^{-5}$ \\
Peak LR: other trainable parameters & $1\times10^{-5}$ \\
LR schedule & OneCycle; 10\% warmup and cosine decay \\
Backbone mixed precision & bfloat16 \\
Gradient-norm clipping & 1.0 \\
Predicted / calibrated ray probabilities & 0.85 / 0.15 \\
Scaled RoPE training-scale jitter & $\log s\sim\mathcal U(\log 0.5,\log 2.0)$ \\
\bottomrule\end{tabular}
\end{table}

\subsection{Training Data and Sampling Mixture}

The training data span three native imaging modalities. Pinhole data include ScanNet~\cite{scannet}, MegaDepth~\cite{megadepth}, MatrixCity~\cite{matrixcity}, Hypersim~\cite{hypersim}, ARKitScenes~\cite{arkitscenes}, CO3Dv2~\cite{co3d}, BlendedMVG~\cite{blendedmvs}, Taskonomy~\cite{taskonomy}, and OmniWorld~\cite{omniworld}. Native fisheye data come from ASE~\cite{scenescript}. ERP training uses observations from PanoCity~\cite{panovggt} and TartanAir~\cite{tartanair}. These sources provide multi-view observations of indoor and outdoor environments, objects, and cities. Holo360D and its derived fisheye and pinhole observations are excluded from training the main model.

Training first selects a data branch and observation-generation route, then samples the input resolution, view count, and OACS geometry target. In addition to native observations, the mixture includes ERP-to-fisheye, ERP-to-pinhole, and fisheye-to-pinhole routes, expanding coverage of projection, orientation, and FoV. OACS generates connected candidates within each camera's feasible covisibility graph and selects training view groups according to Standard, Low-overlap, Low-parallax, Long-chain, and Weak-connectivity targets.

\begin{table}[!tbp]
\centering
\caption{\textbf{Training data and sampling mixture.} Normalized branch weights (\%) for native observations, generated pinhole views, and generated fisheye views, grouped by source. All columns share the same normalization denominator. Dashes indicate unconfigured branches; values are rounded to two decimal places.}
\label{tab:data_mixture}
\scriptsize\setlength{\tabcolsep}{3pt}\renewcommand{\arraystretch}{1.15}
\begin{tabular}{lrrrr}\toprule
Data source & Native & \shortstack{Generated\\pinhole} & \shortstack{Generated\\fisheye} & \shortstack{Source\\total} \\
\midrule
ScanNet & 5.19 & — & — & 5.19 \\
MatrixCity street & 0.57 & — & — & 0.57 \\
MatrixCity aerial & 1.14 & — & — & 1.14 \\
MegaDepth & 2.26 & — & — & 2.26 \\
OmniWorld & 14.15 & — & — & 14.15 \\
Taskonomy & 2.60 & — & — & 2.60 \\
ARKitScenes & 3.77 & — & — & 3.77 \\
Hypersim & 4.57 & — & — & 4.57 \\
BlendedMVG & 2.28 & — & — & 2.28 \\
CO3Dv2 & 3.77 & — & — & 3.77 \\
ASE & 7.20 & 2.25 & — & 9.45 \\
PanoCity & 6.28 & 0.33 & 3.43 & 10.05 \\
TartanAir & 25.14 & 1.31 & 13.74 & 40.19 \\
\textbf{Total} & \textbf{78.94} & \textbf{3.89} & \textbf{17.17} & \textbf{100.00} \\
\bottomrule\end{tabular}
\end{table}

Generated observations retain the source sequence's scene content while adding diversity in projection, orientation, and FoV.

\subsection{Input Resolutions and Observation Groups}

Training samples resolutions from each source's candidate set and adjusts the view count according to image area, exposing the model to both high-resolution observations and longer view groups. Most sources allow 2–30 views, while CO3Dv2 allows 2–8. The actual view count is also constrained by the image budget at the selected resolution. Pinhole data use multiple aspect ratios, fisheye data retain a square canvas and valid imaging region, and ERP data preserve the full 2:1 equirectangular layout. Cross-camera observations use the resolution configuration of their target camera.

\begin{table*}[!t]
\centering
\caption{\textbf{Input resolutions by training source.} Sizes are given as $W\times H$. Sources sharing the same candidate set are grouped together.}
\label{tab:input_resolutions}
\small\setlength{\tabcolsep}{4pt}\renewcommand{\arraystretch}{1.15}
\begin{tabular}{@{}p{.27\textwidth}p{.68\textwidth}@{}}\toprule
Data source & Input resolution candidates \\
\midrule
ScanNet, CO3Dv2 & $280\times224$, $420\times336$, $560\times448$, $448\times448$, $616\times336$ \\
MegaDepth, MatrixCity aerial, OmniWorld & $336\times224$, $504\times336$, $672\times448$, $448\times448$, $672\times378$ \\
MatrixCity street, Taskonomy & $224\times224$, $336\times336$, $448\times448$, $504\times336$, $336\times448$ \\
Hypersim, BlendedMVG, ARKitScenes & $280\times210$, $392\times294$, $560\times420$, $448\times448$, $672\times378$ \\
ASE and generated fisheye observations & $224\times224$, $336\times336$, $448\times448$, $518\times518$ \\
ERP data & $448\times224$, $672\times336$, $896\times448$ \\
\bottomrule\end{tabular}
\end{table*}

Scaled RoPE normalizes patch-center coordinates to a range independent of grid size and follows the scale-jittering idea of DINOv3~\cite{dinov3}. During training, each multi-view sample shares one scale factor drawn uniformly in log space; at inference, this factor is fixed to 1. Positional-scale jitter and input-resolution variation therefore participate jointly in training. For an $h\times w$ patch grid, position $(x,y)$ is encoded using scale factor $b$ as $p_{xy}=b\bigl(2(x+1/2)/w-1,\,2(y+1/2)/h-1\bigr)$. For fixed $b$, the same relative image location has identical coordinates across resolutions.

\subsection{Data Augmentation}

\paragraph{Appearance and pinhole observations.}All sources use color, JPEG compression, and blur augmentation with the parameters in Table~\ref{tab:augmentation}. Pinhole observations are resized isotropically and cropped to obtain inputs with different aspect ratios. When principal-point jitter is enabled, a target principal point is sampled in normalized coordinates within $[0.4,0.6]^2$, and the actual window is determined subject to valid-crop constraints. Images and geometric references are transformed together, retaining the corresponding camera calibration.

\paragraph{Cross-camera observation generation.}ERP-to-fisheye candidates cover FoVs of $100^\circ$–$165^\circ$, with a shared FoV within each observation group and separately sampled orientations. ERP-to-pinhole candidates constrain both horizontal and vertical FoVs to $30^\circ$–$100^\circ$ and add per-frame orientation jitter around a common world direction. ASE-to-pinhole candidates select narrower views near the source fisheye's optical axis. Native ASE also proposes FoV-expansion candidates with probability 0.2, varying the lens configuration while retaining support from the source observation. Candidate footprints enter bidirectional covisibility checks; joint selection is followed by synchronized generation of RGB, depth, rays, and poses. The ranges in Table~\ref{tab:augmentation} define candidate priors, while the actual training observations are determined by joint selection under covisibility constraints.

\begin{table*}[!t]
\centering
\caption{\textbf{Data augmentation parameters.} Appearance variation and candidate camera configurations. Angles are in degrees.}
\label{tab:augmentation}
\small\setlength{\tabcolsep}{4pt}\renewcommand{\arraystretch}{1.15}
\begin{tabular}{@{}p{.27\textwidth}p{.68\textwidth}@{}}\toprule
Augmentation & Parameters \\
\midrule
Color variation & Brightness, contrast, saturation, and gamma: 0.7–1.3; hue: $-$0.1–0.1 \\
JPEG compression & Probability 0.5; quality 20–100 \\
Blur & Probability 0.5; downsample and restore with scale 0.25–1 \\
Target pinhole principal point & When jitter is enabled, normalized target in $[0.4,0.6]^2$, subject to valid-crop constraints \\
Native TartanAir ERP branch & Horizontal cyclic shift with probability 0.9; displacement of $-$0.5–0.5 image widths \\
ERP $\rightarrow$ fisheye & FoV 100–165; yaw 0–360; pitch $-$45–45 \\
ERP $\rightarrow$ pinhole & Horizontal / vertical FoV 30–100; base yaw 0–360 and pitch $-$30–30; per-frame yaw / pitch jitter $-$5–5 \\
ASE $\rightarrow$ pinhole & Horizontal / vertical FoV 30–100; yaw / pitch $-$12–12 relative to the source optical axis \\
ASE FoV expansion & Candidate probability 0.2; FoV multiplier 1.3–2.5, capped at 160; tilt at most 15 \\
\bottomrule\end{tabular}
\end{table*}

\subsection{Loss Definitions}
\label{sec:supp_losses}
\input{paper/loss_details}

\section{Covisibility Graph Construction and Augmented Observation Selection}

\subsection{Feasible Covisibility Graph}

We build a sparse covisibility graph over each complete sequence, checking both local and global candidate frame pairs. Pinhole, fisheye, and ERP observations use their respective unprojection, projection, and valid domains. Pinhole z-depth is converted to 3D points during unprojection, whereas fisheye and ERP observations use radial distance. For ERP, we sample directions and accumulate covisibility on a cubemap to avoid the polar bias of counting equirectangular pixels directly.

The superscript $*$ denotes geometry supplied by the training data. A source pixel $u$ is unprojected using its camera model and depth to obtain $X_i^*(u)$, then transformed and projected into the target camera:

\begin{equation}
v=\pi_j\!\left((R_j^*)^\top
\left(R_i^*X_i^*(u)+t_i^*-t_j^*\right)\right).
\label{eq:project}
\end{equation}

Here, $\pi_j$ is the target camera's native projection, and $(R_i^*,t_i^*)$ maps camera $i$ to the shared coordinate frame.

Each direction is evaluated for depth matching, overlap, and area consistency. The relative depth-error threshold is 0.02, and overlap $o$ is the fraction of valid source samples that pass the match. For local neighborhoods passing the depth check, we compute symmetric area distortion $a=\max(|\det J|,|\det J|^{-1})$ from the projection Jacobian and record its median and 90th percentile. The valid-area fraction $s_a$ is the fraction of matched samples for which this local quantity can be computed; $f_4$ is the fraction of these valid area samples satisfying $a\le4$. Thus, $o\,s_a\,f_4$ is the fraction of valid source samples with both a depth match and limited area distortion.

An edge is retained when both directions satisfy the depth-consistency, overlap, and area-consistency criteria in Table~\ref{tab:covis_parameters}. These admissible relations form the feasible covisibility graph used by OACS. The checks establish geometric support, while OACS controls the observability of the selected view groups.

\begin{table}[!tbp]
\centering
\caption{\textbf{Parameters for covisibility checks and online selection.} Offline criteria apply independently to both directions; online thresholds control relation retention and source-cell coverage.}
\label{tab:covis_parameters}
\footnotesize\setlength{\tabcolsep}{3pt}\renewcommand{\arraystretch}{1.15}
\begin{tabular}{@{}p{.48\columnwidth}p{.46\columnwidth}@{}}\toprule
Item & Setting \\
\midrule
Relative depth error & $<0.02$ \\
Overlap and valid-area fraction & $o\ge0.10$, $s_a\ge0.10$ \\
Limited area distortion & $f_4\ge0.05$, $o\,s_a\,f_4\ge0.01$ \\
Area-distortion percentiles & Median $\le16$; 90th percentile $\le64$ \\
Pinhole/fisheye relation grid & $5\times6$, 30 cells \\
ERP relation grid & $6\times2\times2$, 24 cells \\
Within-cell footprint samples & $3\times3$ \\
Full candidate pool & 3 prior + 1 conservative candidate \\
Native/generated-fisheye/generated-pinhole $\tau$ & 0.50 / 0.25 / 0.10 \\
Covisible source-cell coverage threshold $\eta$ & 0.5 \\
Maximum resampling attempts & 16 \\
\bottomrule\end{tabular}
\end{table}

\subsection{Spatial Relations and Footprints}

Pinhole and fisheye source images use a $5\times6$ grid; ERP uses six cubemap faces with a $2\times2$ grid per face. Each edge stores $B_{i\to j}$ and $B_{j\to i}$ independently. A single depth-consistent sample establishes a relation between its source and target cells. A 32-bit bitset per source cell encodes reachable target cells, requiring 240 and 192 bytes per bidirectional relation for the two grid types, respectively. Online selection reads only the $N-1$ edges of the current sampling tree.

Candidate footprints are estimated using $3\times3$ samples within each source cell, recording the retained fraction of that cell. Crops query the source image directly. Projection and orientation changes instead project source rays into the candidate camera and check its valid domain. Cross-camera candidates retain the original source grid and can therefore query the same spatial relations.

The main paper defines bidirectional relation retention $q$. Covisible source-grid support sums footprint coverage over source cells with correspondences, counting each cell once:
\begin{equation}
m_{i\to j}(k)=\sum_g s_i^k(g)\,\mathbf{1}\!\left[\exists h:\ B_{i\to j}(g,h)=1\right].
\label{eq:supp_support}
\end{equation}
Compatibility requires both directions to meet retention threshold $\tau$ and support threshold $\eta$:

\begin{equation}
\begin{aligned}
C_{ij}(k,l)={}&\mathbf{1}\!\left[
\min\{q_{i\to j}(k,l),q_{j\to i}(l,k)\}\ge\tau
\right]\\
&\cdot\mathbf{1}\!\left[
\min\{m_{i\to j}(k),m_{j\to i}(l)\}\ge\eta
\right].
\end{aligned}
\label{eq:compatibility}
\end{equation}

Here, $\mathbf{1}[\cdot]$ is the indicator function. In Table~\ref{tab:covis_parameters}, $\eta=0.5$ requires cumulative coverage of at least half a source cell; $\tau$ depends on the native, generated-fisheye, or generated-pinhole branch.

\subsection{Candidate Pools and Tree-based Selection}

The full candidate pool contains three prior candidates and one conservative candidate. Prior candidates follow the augmentation distributions in the preceding section. The conservative candidate is chosen using coverage scores over incident edges; cross-camera paths jointly choose fallback orientations when needed. At runtime, the sampler first tries an entire-tree configuration with one prior candidate per frame. If it satisfies the relation constraints, rendering proceeds immediately. Otherwise, these candidates are reused and the full pools are completed.

\renewcommand{\thealgorithm}{S\arabic{algorithm}}
\begin{algorithm*}[t]
\caption{Covisibility-preserving selection of augmented observations. Given a sequence covisibility graph, a target view count, and sampling conditions, the algorithm selects augmented observations that retain compatible shared support along the sampling tree.}
\label{alg:covis_selection}
\begin{algorithmic}[1]
\State Use OACS to select a connected view group and retain its sampling tree $\mathcal T$.
\State Propose candidates and compute their footprints; construct compatibility matrices on tree edges using bidirectional $q$ and $m$.
\State Compute candidate feasibility from leaves to root: a candidate must have at least one compatible, subtree-feasible candidate in every child node.
\State Starting from a feasible root, sample a compatible assignment from top to bottom, prioritizing prior candidates whenever feasible.
\State Render only the selected configuration, synchronously producing RGB, depth, rays, and poses, and check the final valid geometry.
\State If the single-prior path produces no valid geometry after rendering, retry with the full candidate pools. If the full pools fail, resample, for at most 16 attempts.
\end{algorithmic}
\end{algorithm*}

For a fixed sampling tree and candidate pools, all leaf candidates are subtree-feasible. Since each subtree connects to the rest only through its parent, the recurrence makes root feasibility equivalent to the existence of an entire-tree compatible assignment within these pools. Once compatibility matrices are available, dynamic programming takes $O(NJ^2)$ time. Caching the matrices and backtracking sets takes $O(NJ^2)$ space, with $J=4$ by default.

\subsection{OACS Candidate Generation and Observability Descriptors}
\label{sec:supp_ocas}

OACS controls observation geometry within each camera's feasible covisibility graph. Projection, FoV, and the acquisition trajectory shape the overlap, parallax, and topology available in this graph. Target-conditioned selection uses relative observability descriptors to select training view groups within this feasible range.

Given a camera-specific feasible graph $G_c$, a root, and a requested view count $N$, OACS generates up to $K$ distinct connected candidates. Observability descriptors are computed on each candidate's induced graph, including all admissible edges between its selected views. Each candidate also retains a sampling tree for subsequent augmentation selection.

We describe each candidate by
\begin{equation}
    \mathbf d(S)=\bigl(O_{50}(S),P_{50}(S),R(S),D(S),\lambda_2(S)\bigr),
\end{equation}
where $O_{50}$ is the median bidirectional overlap over eligible induced edges,
$P_{50}$ is the median triangulation angle over reliable edges, $R$ and $D$ are
the radius and diameter of the induced graph, and $\lambda_2$ is the second-smallest
eigenvalue of its normalized graph Laplacian.  We additionally record the number
of informative edges, the number of low-parallax edges, and the fraction of
temporally adjacent edges as support diagnostics.

Parallax thresholds are calibrated within each sequence's feasible graph.  Reliable-edge triangulation angles are divided using the
$0.30$ and $0.70$ quantiles.  A candidate is considered supported when it contains
at least one informative edge and its adjacent-edge ratio is at most $0.75$.
The Low-parallax target additionally requires at least three low-parallax edges.

\subsection{Camera-relative Target Construction}

The five target buckets are defined by relative positions within the current candidate pool.  Let $q=0.25$, and let $Q_q(\cdot)$
denote the empirical $q$-quantile over the candidates.  OACS uses five targets:
\begin{itemize}
    \item \textbf{Standard:} supported candidates close to the candidate-wise
    medians of overlap, parallax, graph radius, and connectivity.  We sum the
    range-normalized absolute deviations from these medians and retain the lowest
    $q$ fraction of this centrality score.

    \item \textbf{Low overlap:} supported candidates satisfying
    $O_{50}(S)\le Q_q(O_{50})$.

    \item \textbf{Low parallax:} supported candidates satisfying
    $P_{50}(S)\le Q_q(P_{50})$ and containing at least three low-parallax edges.

    \item \textbf{Long chain:} supported candidates in the highest $q$ fraction
    of the topology score
    \begin{equation}
        T(S)=\frac{R(S)-R_{\min}}{R_{\max}-R_{\min}}
        +\frac{D(S)-D_{\min}}{D_{\max}-D_{\min}},
    \end{equation}
    with $T(S)>0$.

    \item \textbf{Weak connectivity:} supported candidates satisfying
    $\lambda_2(S)\le Q_q(\lambda_2)$.
\end{itemize}
If multiple candidates satisfy a target, one is selected using a random seed
derived from the current training sample.  This selection controls the primary geometric direction of each target within the camera-specific feasible range.

\subsection{Training Mixture and Fallback}

\begin{figure}[t]
\centering
\includegraphics[width=\linewidth]{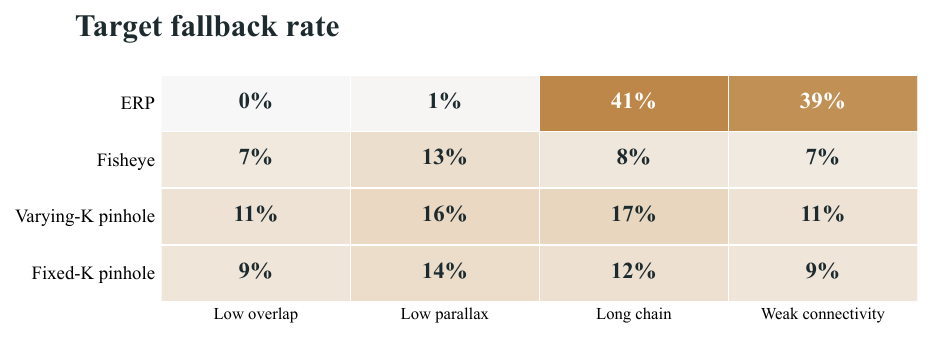}
\caption{\textbf{OACS target fallback rates.} Cells show the percentage of requests requiring fallback because no candidate meets both the requested target and support constraints. The nearest supported candidate is selected.}
\label{figs:ocas_fallback}
\end{figure}

\begin{figure*}[t]
\centering
\includegraphics[width=\linewidth]{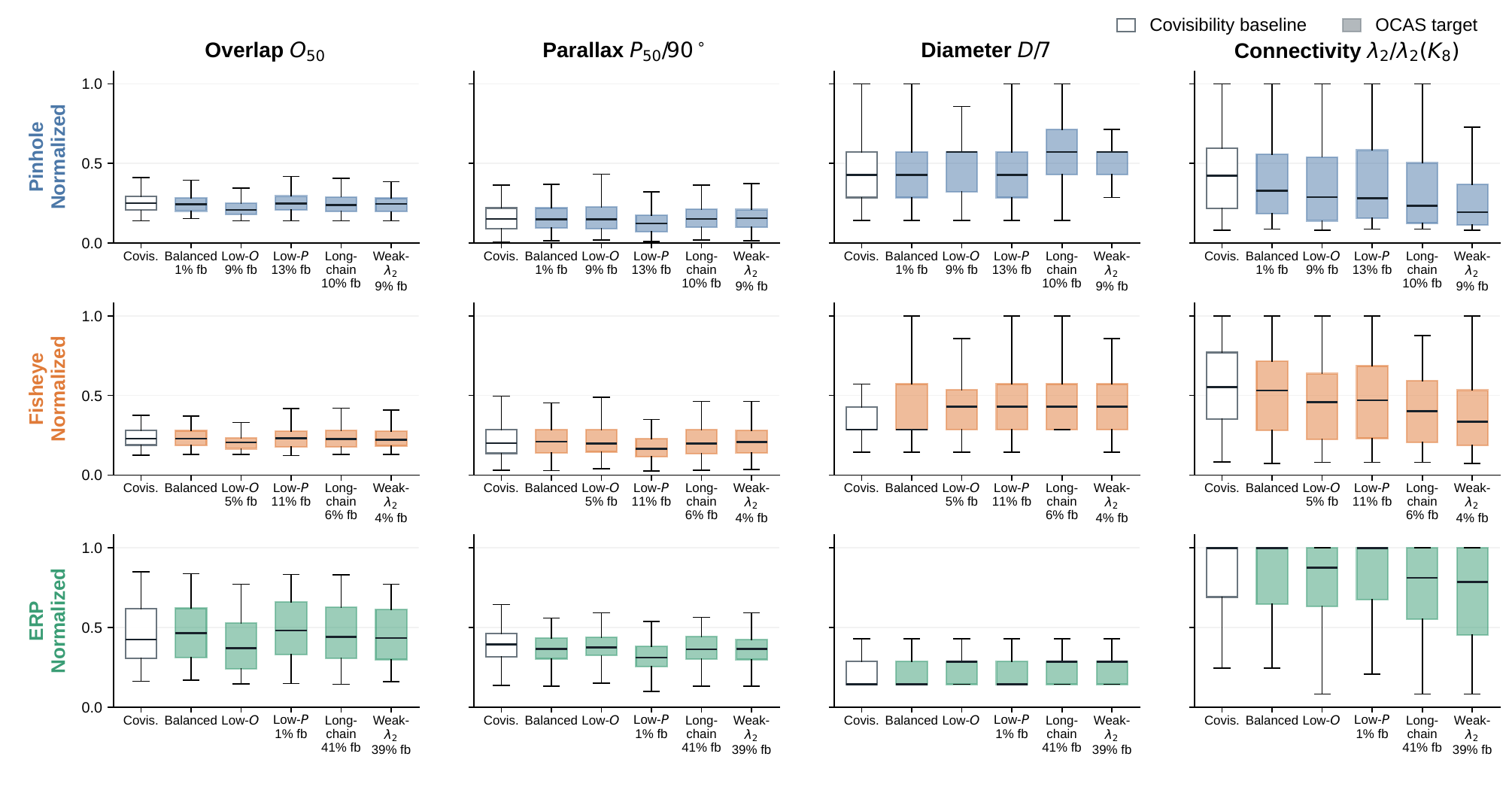}
\caption{\textbf{Target-conditioned geometric distributions of OACS.} Rows
correspond to Pinhole, Fisheye, and ERP cameras; columns show normalized overlap,
parallax, graph diameter, and algebraic connectivity.  White boxes denote the baseline sampling method based on covisibility ratios.  Colored boxes show the samples returned under
Standard, Low-overlap, Low-parallax, Long-chain, and Weak-connectivity requests,
with fallback rates reported below the target labels.  Center lines, boxes, and
whiskers denote medians, interquartile ranges, and $1.5$ times the interquartile
range, respectively; outliers are omitted.  Distributions are normalized within each camera type.}
\label{figs:ocas_dist}
\end{figure*}

Let $\mathcal T_{\mathrm{OACS}}$ denote the five targets above.  In our experiments,
we generate up to $K=24$ unique connected candidates per sample and use the fixed
target-request mixture
\begin{equation}
    p(t)=
    \begin{cases}
        0.60, & t=\mathrm{standard},\\
        0.10, & t\in\mathcal T_{\mathrm{OACS}}
        \setminus\{\mathrm{standard}\}.
    \end{cases}
\end{equation}
All camera models share this target-request mixture. Each request selects a supported candidate within the current camera's feasible graph. If no candidate satisfies both the requested target and its support constraints, OACS returns a supported candidate closest to the requested target boundary, as summarized in Figure~\ref{figs:ocas_fallback}. ERP has higher fallback rates for Long-chain and Weak-connectivity because these extreme topology targets are harder to satisfy within its constrained cubemap graph. Fallback selects the nearest supported connected candidate, so the sample remains valid but may not exactly match the requested target.
Figure~\ref{figs:ocas_dist} summarizes detailed target-conditioned geometric distributions of OACS. OACS shifts each metric toward its requested regime while preserving variation among feasible view groups.

The paired response matrix summarizes target control, while the distributions show the geometry of the returned view groups. Unless otherwise specified, we use $K=24$, $q=0.25$, a minimum valid-correspondence ratio of $0.50$, parallax quantiles $(0.30,0.70)$, at least one informative edge, at least three low-parallax edges for the Low-parallax target, and a maximum adjacent-edge ratio of $0.75$.

\section{Full Evaluation Protocols and Results}

\subsection{Pinhole Benchmark Protocols}

We follow the task organization of Pi3~\cite{pi3} to evaluate point clouds, trajectories, monocular and video depth, and relative poses. We jointly compare six configurations: image-only Pi3X, DA3-Giant-1.1, WiD3R, and GRACE, together with Pi3X and GRACE supplied with calibrated rays. Depth and pose guidance are disabled in these comparisons. Within each task, all methods use the same test sequences and frame selection, with valid sequence counts reported alongside the full results.

Point clouds are first aligned by a Sim(3) estimated from corresponding points, followed by point-to-point ICP refinement of the rigid alignment. The ICP distance threshold is 0.1 m, or equivalently 100 mm for DTU. Acc. and Comp. measure nearest-neighbor distances in the two directions, and NC averages the two directional normal-consistency scores. Metrics are computed per sequence and then averaged across sequences. Distances are reported in mm for DTU and m for the other point-cloud datasets.

Trajectories use evo with Sim(3) alignment. ATE is the root mean square error of camera-center positions. RPE-T and RPE-R are the root mean square errors of relative translation and rotation between adjacent frames, in m and degrees, respectively. Six of the 100 candidate ScanNet sequences contain invalid reference poses; all methods use the same 94 valid sequences.

Monocular depth is inferred independently for each frame and scale-aligned by the ratio of the reference and predicted depth medians. Video depth is inferred jointly over each sequence, with a single scale and shift fitted using an L1 objective over all valid sequence pixels. Predictions are restored to the reference depth grid before computing AbsRel and $\delta_1$, whose threshold is 1.25. NYUv2~\cite{nyu} uses 654 test images. For GRACE and Pi3X, the nominal loading width is 518 for point-cloud tasks and 512 for the remaining tasks, with actual dimensions aligned to 14-pixel patches. Point-cloud and depth tasks retain the image extent, whereas trajectory tasks follow the original center-cropping protocol.

CO3Dv2 and RE10K use a fixed set of 10 frames per sequence and evaluate all 45 unordered frame pairs. RRA and RTA are the fractions of rotation and translation-direction errors below a threshold. Following the original protocol, translation-direction error uses $\min(\theta,180^\circ-\theta)$. AUC measures the area under the cumulative accuracy curve for the maximum of the two angular errors. Full results include thresholds of $5^\circ$, $15^\circ$, and $30^\circ$, all reported as percentages.

\subsection{Full Public Benchmark Results}

Table~\ref{tab:fullpublic} collects the full point-cloud, trajectory, depth, and relative-pose results, including denser 7Scenes observations, sparse NeuralRGBD observations, and all angular thresholds for CO3Dv2 and RE10K. Rows are organized by task, and all six method configurations are ranked together.

The full results further show the value of explicit observation directions for sparse reconstruction. On NeuralRGBD-sparse, supplying camera rays reduces GRACE's Acc. from 0.053 m to 0.038 m and Comp. from 0.049 m to 0.034 m. Complementing the DTU and NeuralRGBD results in the main paper, this result shows that ray conditioning supports distance and scene-structure recovery across different observation densities.

\input{paper/table_s3}

\subsection{Holo360D UniEval Construction and Scoring}

We use 16 scenes from the official Holo360D~\cite{holo360d} test split: 12 indoor and 4 outdoor scenes. Each source sequence produces ERP, fisheye, fixed-intrinsics pinhole, and per-frame-intrinsics pinhole observations, preserving temporal order, camera centers, and reference scene geometry. All test source scenes and their derived observations are excluded from training the main model.

ERP retains the stabilized full-sphere observations. Fisheye uses equidistant projection with a fixed FoV within each scene and FoVs spanning $120^\circ$–$160^\circ$ across scenes. Nominal horizontal and vertical pinhole FoVs are sampled independently from $60^\circ$–$100^\circ$, with principal points displaced from the canvas center by up to 10\% of each axis length. Fixed Pinhole retains its camera configuration within a sequence, whereas Per-frame Pinhole resamples it at each frame.

The three derived observation types share a smoothly varying virtual orientation to evaluate reconstruction under combined real translation and changing viewing directions. Yaw completes a turn every 256 source frames; pitch and roll are bounded by $\pm20^\circ$ and $\pm6^\circ$, respectively. Random temporal knots are 48–96 frames apart and use quintic smoothstep interpolation. RGB uses bilinear resampling, while radial distance and valid domains use nearest-neighbor resampling, with camera poses updated consistently.

For each of the 16 scenes and four camera types, we construct an independent covisibility graph, yielding 64 graphs. With seed 42, connected graph expansion samples 20 distinct frames per set, ordered by their source timestamps. Each camera type uses five sets per indoor scene and ten per outdoor scene: 60 indoor and 40 outdoor sets, totaling 400 across the four types. All methods share the frozen frame lists within each camera type; different types have independently sampled lists. The scoring domain intersects finite positive reference depth, the original geometric validity mask, and pixels with $\mathrm{label\_masks}=0$, without additional distance clipping or semantic segmentation.

\begin{table*}[!t]
\centering
\caption{\textbf{Holo360D UniEval observation configurations.} All four types share source ERP sequences. Sizes are $W\times H$.}
\label{tab:holo_observations}
\small\setlength{\tabcolsep}{3pt}\renewcommand{\arraystretch}{1.0}
\begin{tabular}{@{}p{.16\textwidth}p{.21\textwidth}p{.57\textwidth}@{}}\toprule
Observation & Generation size & Camera configuration \\
\midrule
ERP & Source dimensions & Full $360^\circ\times180^\circ$ FoV \\
Fisheye & $1280\times1280$ & Equidistant; FoV $120^\circ$–$160^\circ$, fixed within each scene \\
Fixed Pinhole & Determined by FoV & $f_x=f_y=320$ px; horizontal/vertical FoV $60^\circ$–$100^\circ$; principal-point displacement up to 10\% of each axis length \\
Per-frame Pinhole & Determined per frame by FoV & Same parameter ranges as Fixed Pinhole, resampled per frame \\
\bottomrule\end{tabular}
\end{table*}

Baseline inference sizes refer to configurations in their official repositories. DA3~\cite{da3} uses its default processing resolution of 504 pixels as a reference, WiD3R~\cite{wid3r} uses the official demo size of $518\times336$, and PanoVGGT~\cite{panovggt} uses the released high-resolution model's $1036\times518$ configuration. Actual model inputs are listed in Table~\ref{tab:holo_inference}. Spatial predictions are restored to common scoring grids: $1036\times518$ for ERP, $518\times518$ for fisheye, and aspect-preserving pinhole resizing to a long side of 504 followed by padding to a patch-aligned canvas. Images and supplied rays are transformed from the scoring grid to each model's input grid; interpolated rays are renormalized. Resolution experiments use linear scales of 1.0, 0.75, and 0.5 relative to each method's reference input, while keeping scoring grids, projection, FoV, and test windows unchanged.

\begin{table}[!tbp]
\centering
\caption{\textbf{Model input sizes for Holo360D UniEval.} ``Long side 504'' denotes aspect-preserving resizing and padding; dashes indicate configurations not evaluated.}
\label{tab:holo_inference}
\scriptsize\setlength{\tabcolsep}{3pt}\renewcommand{\arraystretch}{1.0}
\begin{tabular}{lccc}\toprule
Method & ERP & Fisheye & Pinhole \\
\midrule
GRACE/Pi3X & $896\times448$ & $518\times518$ & Long side 504 \\
DA3-Giant-1.1 & $504\times252$ & $504\times504$ & Long side 504 \\
WiD3R & $518\times336$ & $518\times336$ & $518\times336$ \\
PanoVGGT & $1036\times518$ & — & — \\
\bottomrule\end{tabular}
\end{table}

Ray estimation measures angular error between predicted and reference unit directions at valid pixels. For Pi3X, we normalize $[x,y,1]$ from its predicted point-head coordinates at the native inference grid, restore the directions to the scoring grid by bilinear interpolation, and renormalize them. This predicted-ray score is reported with both image-only and calibrated-ray inputs. GRACE with calibrated rays directly uses supplied directions, while PanoVGGT uses fixed ERP geometry; their ray-prediction entries are marked --. Depth is evaluated as radial distance $\|\mathbf X\|$, using one scale $\operatorname{median}(d/\hat d)$ over all valid pixels in each set before computing AbsRel and $\delta_1$ (threshold 1.25). ATE and relative translation errors use within-set Sim(3)-aligned poses. RPE-R is the mean relative rotation error over all frame pairs in a set. Depth and pose guidance are disabled in quantitative comparisons.

For each camera type, metrics are averaged over sets within each scene and then equally across scenes within the indoor or outdoor split. Indoor and outdoor results are reported separately, so the larger sampling count per outdoor scene does not increase its scene weight. The main comparison uses the fixed 300k-step GRACE checkpoint.

\subsection{Cross-Dataset Generalization Comparison}
\label{sec:supp_cross_dataset}

We compare WiD3R, GRACE, and GRACE$^{*}$ on FIORD~\cite{fiord}, Stanford2D3D~\cite{stanford2d3d}, and Matterport3D~\cite{matterport3d}. Both methods are evaluated zero-shot; GRACE uses the 300k training model, and WiD3R uses the official Matterport3D-trained weights. GRACE predicts rays from images, while * represents calibrated-ray input. FIORD is reported separately for Indoor and Outdoor, with the Indoor split following the original WiD3R sequences. Stanford2D3D and Matterport3D use rotation-stabilized inputs, with the same stabilization procedure applied to all methods.

FIORD is evaluated only for pose and ray metrics. Stanford2D3D and Matterport3D additionally include depth and point-cloud metrics. Results are summarized separately by dataset and split in Tables~\ref{tab:fiord} and~\ref{tab:erp_generalization}.

On FIORD, GRACE improves all reported metrics over WiD3R on both Indoor and Outdoor. Indoor RPE-r decreases from 3.319$^\circ$ to 1.167$^\circ$, and Outdoor RPE-r decreases from 7.594$^\circ$ to 1.296$^\circ$. The corresponding RayError decreases from 23.477$^\circ$ to 8.215$^\circ$ and from 28.444$^\circ$ to 9.901$^\circ$, respectively. FIORD uses a fisheye camera with a field of view above 200$^\circ$, whereas the training data cover approximately 160$^\circ$ fisheye views. FIORD therefore represents an out-of-distribution fisheye configuration. The promising results show that the pipeline can adapt to camera configurations with broader coverage; the RayError on FIORD could be reduced further with broader ray coverage during training.

On Stanford2D3D, GRACE reduces ATE from 0.698 m to 0.352 m and RPE-r from 1.285$^\circ$ to 0.147$^\circ$, while improving AUC@5/15/30 and the point-cloud Accuracy, Completeness, and NC metrics. On Matterport3D, GRACE achieves lower RPE-r, higher AUC@5/15/30, and lower RayError than WiD3R; WiD3R remains better on ATE, depth, and point-cloud metrics. These results demonstrate the generalization ability of GRACE for ray and relative-rotation estimation, together with its point-cloud reconstruction performance on Stanford2D3D.

All methods use the same valid-domain mask. Rotation stabilization preserves camera centers, window frame sets, and frame order. Depth uses a scale alignment shared across each complete window; scale is not refit per frame.

\input{paper/table_s_fiord}
\input{paper/table_s_erp_generalization}

\begin{figure*}[p]
\centering
\includegraphics[width=\textwidth]{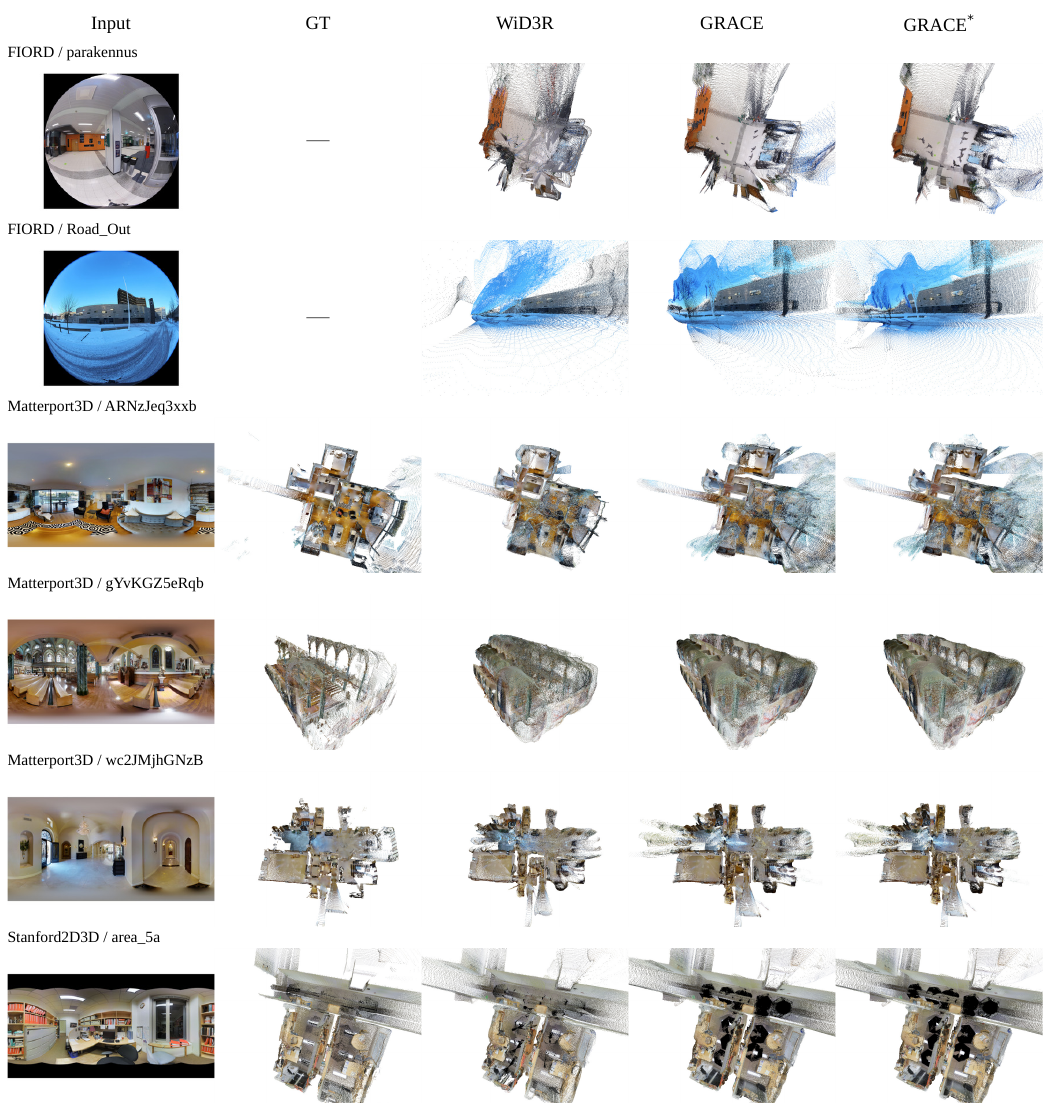}
\caption{\textbf{Cross-dataset reconstruction comparison.} Each row shows a representative input, the available GT point cloud, WiD3R, GRACE, and GRACE$^{*}$ with calibrated rays. All predicted point clouds are aligned to the GT world frame using one trajectory-based Sim(3) per window. Camera views and clipping planes are shared across methods within each scene. Top portions are removed in five scenes to expose internal structures; Road\_Out is shown without clipping. GT point clouds are unavailable for FIORD.}
\label{fig:supp_cross_dataset}
\end{figure*}

Figure~\ref{fig:supp_cross_dataset} compares representative inputs and reconstructions for six scenes.

\paragraph{Comparison on ERP images in native orientations.}
To evaluate reconstruction after adding Matterport3D training data and per-frame rotation augmentation, we compare the official WiD3R model with the fine-tuned GRACE model on Stanford2D3D and Matterport3D without stabilization at test time. For GRACE-FT, we add Matterport3D training scenes to the existing training mixture and apply independent yaw augmentation to each ERP frame, with angles sampled uniformly from $[-180^\circ,180^\circ]$. The 18 Matterport3D test scenes are disjoint from the training scenes, and Stanford2D3D is not used for training. All methods use the same test windows, frame ordering, and evaluation protocol.

Table~\ref{tab:erp_native_ft} shows that GRACE-FT achieves better trajectory, ray, and depth accuracy than WiD3R on both datasets using ERP images in their native orientations, without calibrated rays as input. On Stanford2D3D, ATE decreases from 1.123~m to 0.582~m and AbsRel from 0.1849 to 0.0517; on Matterport3D, ATE decreases from 0.566~m to 0.503~m and AbsRel from 0.0721 to 0.0557. Point cloud accuracy, completeness, and normal consistency also improve on Stanford2D3D. These results show that training with Matterport3D data and per-frame rotation augmentation supports reconstruction from ERP images in native orientations while maintaining reconstruction quality on Stanford2D3D, which is unseen during training.

\input{paper/table_s_erp_native_ft}

\begin{figure}[!tbp]
\centering
\includegraphics[width=\columnwidth]{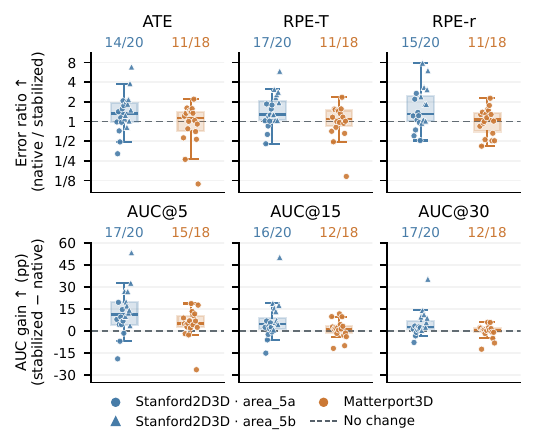}
\caption{\textbf{Stabilization gains after fine-tuning with per-frame rotation augmentation.} Rows show error ratios and AUC gains. Fractions above each panel count improved windows; colors and markers identify datasets and scenes.}
\label{fig:supp_stabilization_gain}
\end{figure}

\paragraph{Stabilization gains after per-frame rotation augmentation.}
Figure~\ref{fig:supp_stabilization_gain} compares GRACE-FT on identical test windows before and after three-axis stabilization, using predicted rays in both settings. Stabilization improves ATE in 14/20 Stanford2D3D windows and 11/18 Matterport3D windows. Stanford2D3D mean ATE decreases from 0.582~m to 0.446~m. On Matterport3D, median ATE decreases from 0.132~m to 0.117~m, while mean ATE increases from 0.503~m to 0.580~m, reflecting uneven gains across windows.

These results indicate that training for inputs with varying yaw requires careful choices of the range of per-frame rotation augmentation and its correlation between frames. Stabilization can substantially improve panoramic reconstruction, yet the gains of the current model remain inconsistent across scenes. Mainstream 360$^\circ$ capture devices and their companion software provide stabilization and orientation correction, allowing reconstruction pipelines to use corrected ERP images directly. Training primarily on stabilized ERP images is therefore a practical direction for improving reconstruction accuracy and robustness across environments while matching existing capture workflows.

\subsection{Ablation Settings and Complete Results}
\label{sec:supp_ablation}

All configurations use models trained for 60k steps and share the same frozen 20-view sets and scoring settings. Each of the four camera types has 100 sets: five sets for each of 12 indoor scenes and ten sets for each of four outdoor scenes, totaling 400 sets. Table~\ref{tab:ablation_full_balanced} provides complete results for the four observation types.

We first average view sets within each scene, then average scenes equally within the indoor and outdoor splits. The same rule applies to every configuration, camera type, metric, and calibrated-ray mode.

\paragraph{Configurations.}A0 is the full configuration with early ray conditioning, covisibility-preserving camera augmentation, and OACS. A1 removes covisibility-preserving camera augmentation. A2 replaces OACS with uniform sampling over each camera's feasible covisibility graph. A3 moves ray conditioning from the input side of the decoder to the output. E/L denote early/output-side ray conditioning, A denotes covisibility-preserving camera augmentation, and O denotes OACS. A superscript star marks calibrated-ray input; ray-prediction error is shown as a dash for these rows.

\input{paper/table_s_ablation_balanced}
\input{paper/table_resolution_stability}

\begin{figure*}[!tp]
\centering
\includegraphics[width=0.8\linewidth]{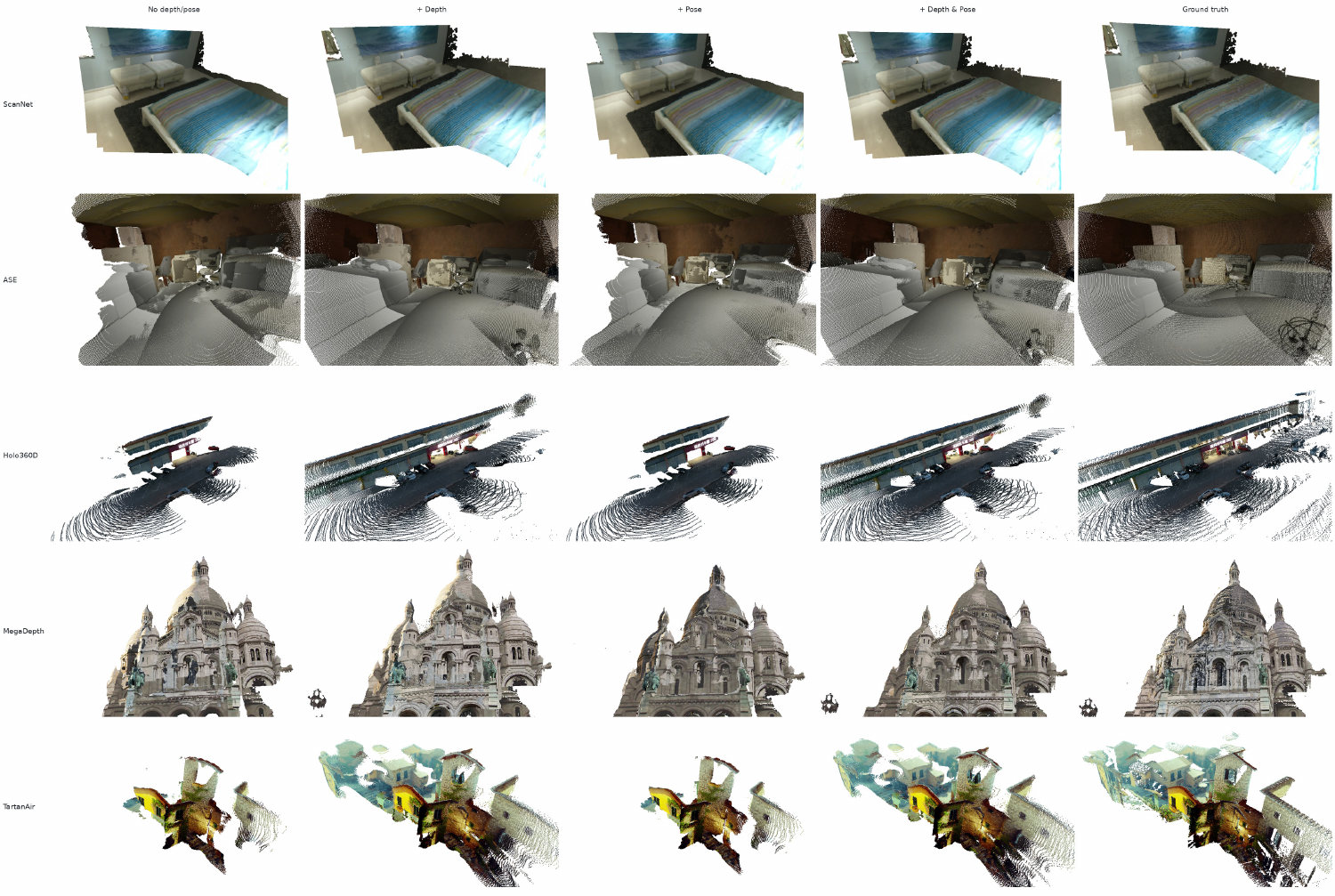}
\caption{\textbf{Optional depth and pose guidance.} Rows cover five datasets; columns show no guidance, depth, pose, both, and GT. All conditions use identical images and calibrated rays. Point clouds use a confidence threshold of 0.1 and a shared viewpoint within each row. Depth guidance, alone or with pose guidance, improves prediction confidence and reconstruction accuracy.}
\label{fig:guidance}
\end{figure*}

\subsection{Resolution Sensitivity}
\label{sec:supp_resolution}

We evaluate GRACE, WiD3R, and PanoVGGT at input scales of $1$, $3/4$, and $1/2$ relative to each method's reference size, with actual dimensions aligned to 14-pixel patches. GRACE uses the same 300k-step checkpoint as the main comparison. All configurations use image-only inputs, with depth and pose guidance disabled. The frozen 20-view sets, FoV, scoring grids, and valid domains remain fixed across scales. Spatial predictions are restored to the common scoring grid, and interpolated rays are renormalized. Metrics are averaged within each scene and then across scenes separately for indoor and outdoor data. PanoVGGT is evaluated on ERP observations.

Table~\ref{tab:resolution_stability} shows that GRACE retains accurate camera and scene geometry as input resolution decreases. At half input scale, its indoor/outdoor ERP ATE is 0.022/0.111 m and AbsRel is 0.056/0.109, compared with 0.177/0.440 m and 0.081/0.150 for PanoVGGT. On fisheye and both pinhole configurations, GRACE also maintains lower pose, depth, and ray errors than WiD3R at half input scale. These results demonstrate reliable geometric estimation across input sizes.

\section{Optional Depth and Pose Guidance}

\subsection{Depth Conditioning}

Alongside images and camera rays, GRACE retains depth and pose inputs adapted from Pi3X~\cite{pi3x}. Supplied rays directly constrain the directions of local points, while depth and pose guide distance and multi-view structure estimation through feature embeddings.

Depth conditioning uses a frame mask to select input views and a pixel mask to identify valid observations. Pinhole z-depth is converted to radial distance using the corresponding calibration, $d=z/r_z$; fisheye and ERP use their native radial distance. Valid distances across the selected frames are normalized by their shared mean. Normalized distance and validity form a two-channel input. A depth encoder extracts patch features, which are added to the corresponding image tokens through a zero-initialized linear fusion layer before subsequent multi-view interaction. Dense and sparse distance observations thus share the same conditioning interface.

\subsection{Pose Conditioning}

Pose conditioning uses valid camera-to-world transformations for at least two frames. Taking the first view with a prior, $a$, as the reference, selected poses are converted to $T_a^{-1}T_i$. Translation is normalized by the mean distance of these views from the reference. This normalization uses the valid pose observations and is independent of depth normalization. During training, depth and pose scales are independently perturbed by factors of 0.9–1.1.

Following Pi3X~\cite{pi3x}, we inject pose information at five multi-view interaction stages using extrinsic-conditioned attention adapted from PRoPE~\cite{prope}, removing its pinhole intrinsic-matrix $K$ embedding. Views with pose priors interact through conditioned attention. The resulting feature residuals are added to image tokens, and subsequent multi-view interaction propagates the geometric information. Unit rays continue to represent camera projection, allowing the same pose-conditioning mechanism to accommodate pinhole, fisheye, and ERP observations.

\subsection{Guidance Examples}

We compare four reconstruction conditions with identical images and calibrated rays: no depth or pose guidance, depth guidance, pose guidance, and both. Depth guidance covers all valid depth observations, while pose guidance uses all valid camera poses. The input frames, resolution, viewpoint, and scoring domain are fixed across conditions. Figure~\ref{fig:guidance} compares five test scenes from shared viewpoints.

\clearpage
\begin{figure*}[p]
\begin{minipage}{\textwidth}
\section{Additional Reconstruction Results}

Figure~\ref{fig:large_scale} presents additional point-cloud reconstructions of challenging real-world scenes, comparing methods from shared reference viewpoints to show scene layout and structural detail.

\par\medskip
{\centering
\includegraphics[width=\linewidth,height=0.78\textheight,keepaspectratio]{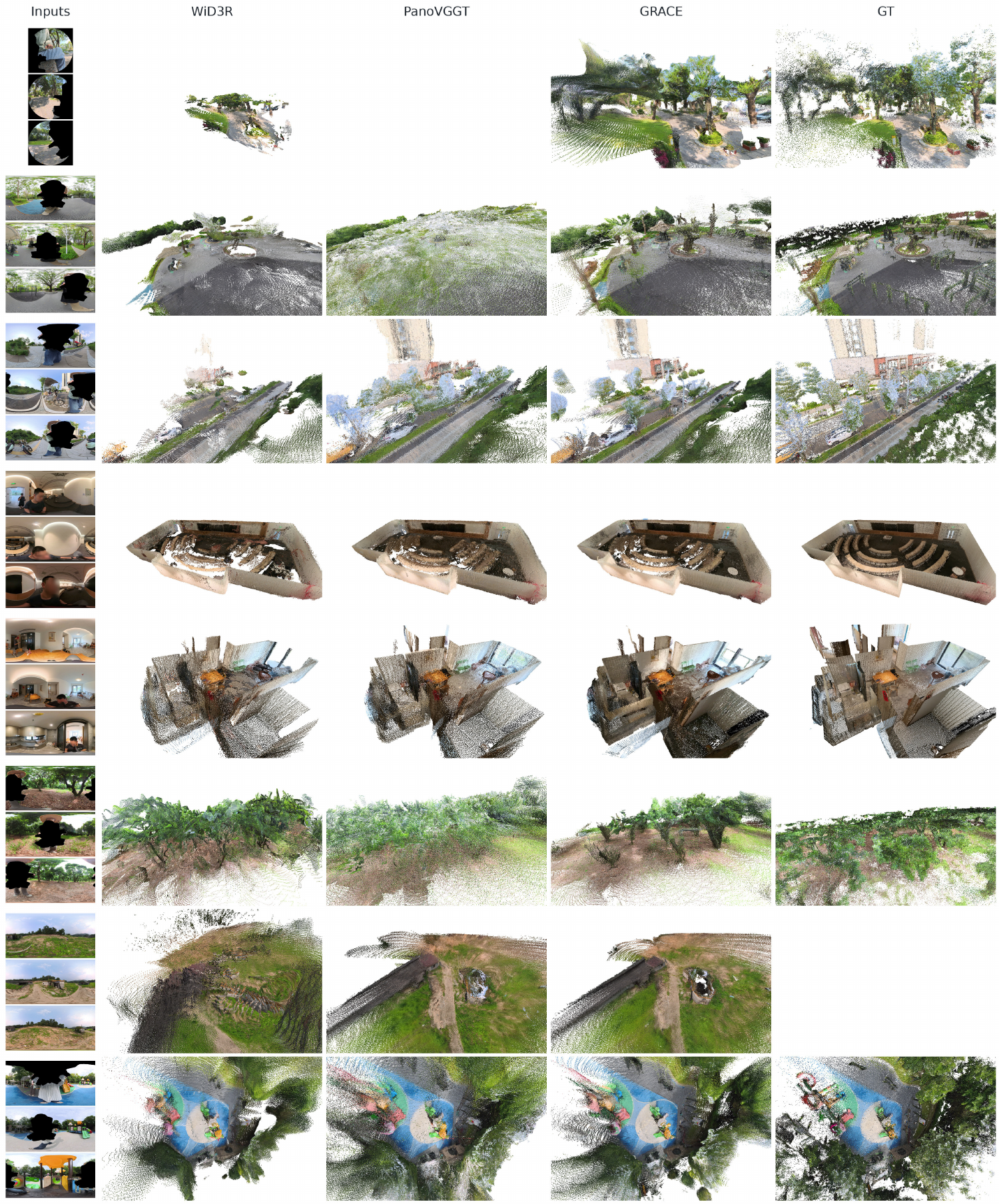}
\par
\caption{\textbf{Reconstruction of challenging real-world scenes.} Columns show example inputs, WiD3R, PanoVGGT, GRACE, and the reference point cloud. GRACE uses calibrated rays. Predictions are aligned using trajectory-based Sim(3) and rendered from a shared viewpoint within each row. PanoVGGT is evaluated on ERP inputs; Oldhouse has no reference depth. Indoor views share a reference-derived height cutoff across all methods. The 164018 and Manytrees references are height-clipped to reveal lower structures; the 7trees reference is uncut. Oldhouse PanoVGGT and GRACE share a height cutoff to remove overhead clutter.}
\label{fig:large_scale}
}
\end{minipage}
\end{figure*}

%% file: paper/loss_details.tex
Geometric, relative-pose, and confidence supervision follow Pi3X~\cite{pi3x}. Ray supervision combines longitude--latitude errors with a Charbonnier distance between three-dimensional unit rays:

\begin{equation}
\mathcal L_{\rm ray}=\lambda_{\rm ang}\mathcal L_{\rm ang}+\lambda_{\rm ch}\mathcal L_{\rm ch}.
\label{eq:supp_ray_joint}
\end{equation}

\noindent\textbf{Geometry, pose, and confidence.} With bars denoting sequence-level scale alignment, the geometric term is

\begin{equation}
\begin{aligned}
\mathcal L_{\rm geom}={}&\ell_1(\bar X,X^*)+\ell_1(\bar d,d^*)\\
&+\mu_n\ell_n+\mu_P\ell_1(\bar P,P^*).
\end{aligned}
\end{equation}

Local point maps, distances, and pose translations share the same scale alignment, and distance supervision uses $\bar d=\|\bar X\|_2$. Here, $\ell_1$ is inverse-depth-weighted L1 over the valid supervision domain, and $\ell_n$ constrains local normals. Inverse-depth weights use pinhole z-depth or fisheye/ERP radial distance according to the camera. The relative-pose term is

\begin{equation}
\mathcal L_{\rm pose}=\ell_H(\bar t_{ij},t_{ij}^*)+\mu_R\ell_{\angle}(R_{ij},R_{ij}^*),
\end{equation}

using Huber error for relative translation and angular error for relative rotation, with a Huber threshold of 0.1. Confidence supervision uses

\begin{equation}
\begin{aligned}
\mathcal L_{\rm conf}&=\operatorname{BCE}\!\left(c,\exp[-50\operatorname{sg}(e)]\right),\\
e&=w\|\bar X-X^*\|_1/3,
\end{aligned}
\end{equation}

where $w$ is the inverse-depth weight and $\operatorname{sg}$ denotes stop-gradient.

\noindent\textbf{Longitude--latitude errors.} Following UniK3D's angular supervision~\cite{unik3d}, we use the $y$ polar axis to define the latitude and longitude of a unit ray $r=(r_x,r_y,r_z)$:

\begin{equation}
\begin{aligned}
\phi(r)&=\operatorname{atan2}\!\left(-r_y,\sqrt{r_x^2+r_z^2}\right),\\
\psi(r)&=\operatorname{atan2}(r_x,r_z).
\end{aligned}
\label{eq:ray_angles}
\end{equation}

This choice places coordinate singularities in the upward and downward directions, away from the main forward-viewing region. Let $M$ be the ray-supervision domain and $\langle\cdot\rangle_M$ the mean over its valid pixels within an observation group. The angular term is

\begin{equation}
\mathcal L_{\rm ang}=\mathbb E_{\rm seq}\!\left[
\sqrt{\left\langle
\frac{|\Delta\phi|+|\operatorname{wrap}(\Delta\psi)|}{2}
\right\rangle_M+10^{-8}}\right],
\label{eq:supp_ray_aggregation}
\end{equation}

where $\Delta\phi=\phi(r)-\phi(r^*)$, $\Delta\psi=\psi(r)-\psi(r^*)$, and $\operatorname{wrap}(a)=\operatorname{atan2}(\sin a,\cos a)$. Latitude and longitude have equal weights, with the circular longitude difference accounting for the seam. The implementation stabilizes normalization and angular computations and sets undefined longitude residuals at exact poles to zero.

\noindent\textbf{Three-dimensional ray Charbonnier distance.} For normalized predicted rays $\hat r$ and reference rays $r^*$, we additionally use

\begin{equation}
\mathcal L_{\rm ch}=\mathbb E_{\rm seq}\!\left[
\left\langle\sqrt{\|\hat r-r^*\|_2^2+\epsilon^2}-\epsilon\right\rangle_M
\right],
\label{eq:supp_ray_charbonnier}
\end{equation}

with $\epsilon=10^{-3}$. This term directly constrains the chord distance between three-dimensional unit directions and complements longitude--latitude supervision. Errors are first averaged over valid pixels within each observation group and then across the batch.

We use $\lambda_g=\mu_n=\lambda_{\rm ch}=1$, $\mu_P=\mu_R=0.1$, $\lambda_p=10$, $\lambda_c=0.05$, and $\lambda_{\rm ang}=0.3$. The effective translation and rotation weights in the pose term are therefore 10 and 1, respectively.

%% file: paper/table_s3.tex
\begin{table*}[!tp]
\centering
\caption{\textbf{Full pinhole benchmark results.} X/D/W/O denote image-only Pi3X/DA3-Giant-1.1/WiD3R/GRACE; Xr/Or use calibrated rays. $n$ is the valid/selected sequence count. Distances are in mm for DTU and m otherwise; rotations are in degrees, and RRA/RTA/AUC are percentages. Lower is better for errors; higher for NC, $\delta_1$, RRA/RTA/AUC. GRACE uses the 300k-step checkpoint. Dark-to-light teal marks the top three ranks, with ties sharing a shade.}
\label{tab:fullpublic}
\begingroup
\definecolor{pThreeFirst}{HTML}{71C0B5}
\definecolor{pThreeSecond}{HTML}{B1DDD6}
\definecolor{pThreeThird}{HTML}{E4F3F1}
\scriptsize\setlength{\tabcolsep}{3pt}\renewcommand{\arraystretch}{1.0}
\begin{tabular}{@{}lllr*{6}{r}@{}}\toprule
Task & Dataset & Metric & $n$ & X & D & W & O & Xr & Or \\\midrule
Point cloud & 7Scenes & Acc & 18/18 & \cellcolor{pThreeThird}0.061 & 0.062 & 0.099 & \cellcolor{pThreeThird}0.061 & \cellcolor{pThreeFirst}0.053 & \cellcolor{pThreeSecond}0.058 \\
 & 7Scenes & Comp & 18/18 & 0.089 & \cellcolor{pThreeSecond}0.074 & 0.193 & 0.082 & \cellcolor{pThreeFirst}0.073 & \cellcolor{pThreeThird}0.075 \\
 & 7Scenes & NC & 18/18 & 0.720 & \cellcolor{pThreeThird}0.722 & 0.629 & 0.720 & \cellcolor{pThreeFirst}0.732 & \cellcolor{pThreeSecond}0.730 \\
 & 7Scenes-dense & Acc & 18/18 & \cellcolor{pThreeFirst}0.020 & 0.021 & 0.046 & 0.024 & \cellcolor{pThreeFirst}0.020 & \cellcolor{pThreeFirst}0.020 \\
 & 7Scenes-dense & Comp & 18/18 & 0.034 & \cellcolor{pThreeThird}0.029 & 0.043 & \cellcolor{pThreeFirst}0.028 & 0.034 & \cellcolor{pThreeFirst}0.028 \\
 & 7Scenes-dense & NC & 18/18 & \cellcolor{pThreeThird}0.679 & 0.652 & 0.640 & 0.677 & \cellcolor{pThreeFirst}0.684 & \cellcolor{pThreeSecond}0.682 \\
 & NeuralRGBD & Acc & 9/9 & \cellcolor{pThreeFirst}0.011 & \cellcolor{pThreeThird}0.013 & 0.057 & 0.056 & \cellcolor{pThreeSecond}0.012 & 0.024 \\
 & NeuralRGBD & Comp & 9/9 & \cellcolor{pThreeFirst}0.014 & \cellcolor{pThreeSecond}0.015 & 0.038 & 0.033 & \cellcolor{pThreeSecond}0.015 & 0.018 \\
 & NeuralRGBD & NC & 9/9 & \cellcolor{pThreeSecond}0.878 & 0.829 & 0.795 & 0.810 & \cellcolor{pThreeFirst}0.881 & \cellcolor{pThreeThird}0.842 \\
 & NeuralRGBD-sparse & Acc & 9/9 & \cellcolor{pThreeSecond}0.034 & \cellcolor{pThreeFirst}0.028 & 0.064 & 0.053 & \cellcolor{pThreeSecond}0.034 & 0.038 \\
 & NeuralRGBD-sparse & Comp & 9/9 & \cellcolor{pThreeThird}0.036 & \cellcolor{pThreeFirst}0.027 & 0.062 & 0.049 & \cellcolor{pThreeThird}0.036 & \cellcolor{pThreeSecond}0.034 \\
 & NeuralRGBD-sparse & NC & 9/9 & \cellcolor{pThreeThird}0.900 & \cellcolor{pThreeFirst}0.905 & 0.830 & 0.855 & \cellcolor{pThreeSecond}0.902 & 0.892 \\
 & DTU & Acc & 22/22 & \cellcolor{pThreeSecond}1.246 & \cellcolor{pThreeThird}1.308 & 5.737 & 5.067 & \cellcolor{pThreeFirst}1.122 & 1.603 \\
 & DTU & Comp & 22/22 & \cellcolor{pThreeThird}1.942 & \cellcolor{pThreeFirst}1.648 & 2.898 & 3.097 & 2.006 & \cellcolor{pThreeSecond}1.891 \\
 & DTU & NC & 22/22 & 0.670 & 0.636 & \cellcolor{pThreeThird}0.674 & \cellcolor{pThreeSecond}0.681 & 0.667 & \cellcolor{pThreeFirst}0.682 \\
 & ETH3D & Acc & 13/13 & \cellcolor{pThreeSecond}0.175 & 0.262 & 0.508 & 0.204 & \cellcolor{pThreeThird}0.187 & \cellcolor{pThreeFirst}0.151 \\
 & ETH3D & Comp & 13/13 & \cellcolor{pThreeSecond}0.196 & 0.319 & 0.560 & 0.221 & \cellcolor{pThreeThird}0.208 & \cellcolor{pThreeFirst}0.180 \\
 & ETH3D & NC & 13/13 & \cellcolor{pThreeThird}0.877 & 0.842 & 0.750 & 0.843 & \cellcolor{pThreeSecond}0.881 & \cellcolor{pThreeFirst}0.883 \\
\midrule
Trajectory & ScanNet & ATE & 94/100 & \cellcolor{pThreeThird}0.030 & 0.033 & 0.078 & 0.032 & \cellcolor{pThreeFirst}0.029 & \cellcolor{pThreeFirst}0.029 \\
 & ScanNet & RPE-T & 94/100 & \cellcolor{pThreeSecond}0.013 & \cellcolor{pThreeSecond}0.013 & 0.022 & \cellcolor{pThreeSecond}0.013 & \cellcolor{pThreeFirst}0.012 & \cellcolor{pThreeSecond}0.013 \\
 & ScanNet & RPE-R & 94/100 & \cellcolor{pThreeSecond}0.351 & \cellcolor{pThreeThird}0.359 & 0.755 & 0.414 & \cellcolor{pThreeFirst}0.346 & 0.397 \\
 & Sintel & ATE & 14/14 & 0.118 & 0.147 & 0.156 & \cellcolor{pThreeThird}0.075 & \cellcolor{pThreeFirst}0.054 & \cellcolor{pThreeSecond}0.060 \\
 & Sintel & RPE-T & 14/14 & \cellcolor{pThreeThird}0.042 & \cellcolor{pThreeThird}0.042 & 0.091 & 0.043 & \cellcolor{pThreeFirst}0.024 & \cellcolor{pThreeSecond}0.038 \\
 & Sintel & RPE-R & 14/14 & \cellcolor{pThreeSecond}0.300 & 0.373 & 0.943 & 0.410 & \cellcolor{pThreeFirst}0.204 & \cellcolor{pThreeThird}0.314 \\
 & TUM & ATE & 8/8 & \cellcolor{pThreeThird}0.012 & \cellcolor{pThreeSecond}0.011 & 0.045 & 0.013 & \cellcolor{pThreeFirst}0.010 & \cellcolor{pThreeThird}0.012 \\
 & TUM & RPE-T & 8/8 & \cellcolor{pThreeThird}0.009 & \cellcolor{pThreeThird}0.009 & 0.035 & \cellcolor{pThreeThird}0.009 & \cellcolor{pThreeSecond}0.008 & \cellcolor{pThreeFirst}0.007 \\
 & TUM & RPE-R & 8/8 & \cellcolor{pThreeSecond}0.309 & \cellcolor{pThreeFirst}0.305 & 0.444 & 0.381 & \cellcolor{pThreeSecond}0.309 & 0.377 \\
\midrule
Video depth & Sintel & AbsRel & 14/14 & \cellcolor{pThreeSecond}0.165 & \cellcolor{pThreeThird}0.202 & 0.213 & 0.205 & \cellcolor{pThreeFirst}0.160 & 0.206 \\
 & Sintel & $\delta_1$ & 14/14 & \cellcolor{pThreeSecond}0.773 & 0.751 & 0.740 & \cellcolor{pThreeThird}0.758 & 0.757 & \cellcolor{pThreeFirst}0.778 \\
 & Bonn & AbsRel & 5/5 & \cellcolor{pThreeFirst}0.032 & 0.039 & 0.048 & \cellcolor{pThreeFirst}0.032 & \cellcolor{pThreeFirst}0.032 & \cellcolor{pThreeFirst}0.032 \\
 & Bonn & $\delta_1$ & 5/5 & \cellcolor{pThreeSecond}0.987 & 0.983 & 0.985 & \cellcolor{pThreeThird}0.986 & \cellcolor{pThreeFirst}0.989 & \cellcolor{pThreeThird}0.986 \\
 & Kitti & AbsRel & 26/26 & \cellcolor{pThreeThird}0.057 & 0.077 & 0.079 & 0.062 & \cellcolor{pThreeSecond}0.056 & \cellcolor{pThreeFirst}0.055 \\
 & Kitti & $\delta_1$ & 26/26 & \cellcolor{pThreeSecond}0.968 & 0.951 & 0.951 & 0.965 & \cellcolor{pThreeSecond}0.968 & \cellcolor{pThreeFirst}0.969 \\
\midrule
Mono depth & Sintel & AbsRel & 14/14 & 0.443 & \cellcolor{pThreeFirst}0.326 & 0.573 & \cellcolor{pThreeThird}0.371 & 0.437 & \cellcolor{pThreeSecond}0.369 \\
 & Sintel & $\delta_1$ & 14/14 & \cellcolor{pThreeThird}0.614 & 0.594 & 0.571 & 0.611 & \cellcolor{pThreeFirst}0.617 & \cellcolor{pThreeSecond}0.616 \\
 & Bonn & AbsRel & 5/5 & 0.044 & 0.054 & 0.063 & \cellcolor{pThreeSecond}0.040 & \cellcolor{pThreeThird}0.043 & \cellcolor{pThreeFirst}0.039 \\
 & Bonn & $\delta_1$ & 5/5 & 0.981 & 0.965 & 0.964 & \cellcolor{pThreeFirst}0.982 & \cellcolor{pThreeFirst}0.982 & \cellcolor{pThreeFirst}0.982 \\
 & Kitti & AbsRel & 26/26 & \cellcolor{pThreeThird}0.071 & 0.076 & 0.086 & \cellcolor{pThreeSecond}0.068 & 0.072 & \cellcolor{pThreeFirst}0.063 \\
 & Kitti & $\delta_1$ & 26/26 & \cellcolor{pThreeThird}0.955 & 0.948 & 0.938 & \cellcolor{pThreeSecond}0.959 & \cellcolor{pThreeThird}0.955 & \cellcolor{pThreeFirst}0.962 \\
 & NYUv2 & AbsRel & 654/654 & \cellcolor{pThreeSecond}0.057 & 0.099 & 0.088 & 0.059 & \cellcolor{pThreeFirst}0.056 & \cellcolor{pThreeSecond}0.057 \\
 & NYUv2 & $\delta_1$ & 654/654 & \cellcolor{pThreeThird}0.954 & 0.893 & 0.915 & \cellcolor{pThreeFirst}0.956 & \cellcolor{pThreeThird}0.954 & \cellcolor{pThreeFirst}0.956 \\
\midrule
Relative pose & CO3Dv2 & RRA@5 & 427/427 & 91.033 & \cellcolor{pThreeThird}92.303 & 28.030 & 88.623 & \cellcolor{pThreeFirst}96.362 & \cellcolor{pThreeSecond}93.958 \\
 & CO3Dv2 & RTA@5 & 427/427 & 78.043 & \cellcolor{pThreeSecond}83.180 & 26.979 & 76.445 & \cellcolor{pThreeFirst}89.992 & \cellcolor{pThreeThird}79.964 \\
 & CO3Dv2 & AUC@5 & 427/427 & 46.188 & \cellcolor{pThreeSecond}57.239 & 3.626 & 41.792 & \cellcolor{pThreeFirst}63.111 & \cellcolor{pThreeThird}50.203 \\
 & CO3Dv2 & RRA@15 & 427/427 & 98.350 & \cellcolor{pThreeFirst}98.850 & 75.545 & 98.730 & \cellcolor{pThreeSecond}98.787 & \cellcolor{pThreeThird}98.782 \\
 & CO3Dv2 & RTA@15 & 427/427 & 90.986 & \cellcolor{pThreeSecond}93.339 & 78.616 & 90.471 & \cellcolor{pThreeFirst}97.117 & \cellcolor{pThreeThird}91.881 \\
 & CO3Dv2 & AUC@15 & 427/427 & 73.134 & \cellcolor{pThreeSecond}78.860 & 27.502 & 71.014 & \cellcolor{pThreeFirst}84.314 & \cellcolor{pThreeThird}75.335 \\
 & CO3Dv2 & RRA@30 & 427/427 & 99.016 & \cellcolor{pThreeFirst}99.344 & 96.987 & \cellcolor{pThreeThird}99.162 & 99.115 & \cellcolor{pThreeSecond}99.173 \\
 & CO3Dv2 & RTA@30 & 427/427 & 95.144 & \cellcolor{pThreeSecond}96.690 & 90.960 & 94.619 & \cellcolor{pThreeFirst}98.439 & \cellcolor{pThreeThird}95.878 \\
 & CO3Dv2 & AUC@30 & 427/427 & 83.158 & \cellcolor{pThreeSecond}87.083 & 54.085 & 81.927 & \cellcolor{pThreeFirst}91.042 & \cellcolor{pThreeThird}84.706 \\
 & RE10K & RRA@5 & 1719/1719 & \cellcolor{pThreeSecond}98.835 & \cellcolor{pThreeThird}98.747 & 92.920 & 98.234 & 98.462 & \cellcolor{pThreeFirst}99.060 \\
 & RE10K & RTA@5 & 1719/1719 & 81.347 & \cellcolor{pThreeSecond}81.745 & 49.085 & 72.611 & \cellcolor{pThreeFirst}87.177 & \cellcolor{pThreeThird}81.515 \\
 & RE10K & AUC@5 & 1719/1719 & \cellcolor{pThreeSecond}64.830 & \cellcolor{pThreeThird}64.163 & 26.663 & 47.119 & \cellcolor{pThreeFirst}71.827 & 63.634 \\
 & RE10K & RRA@15 & 1719/1719 & \cellcolor{pThreeFirst}99.858 & \cellcolor{pThreeThird}99.835 & 99.407 & 99.832 & 99.691 & \cellcolor{pThreeSecond}99.854 \\
 & RE10K & RTA@15 & 1719/1719 & 93.014 & \cellcolor{pThreeThird}93.598 & 82.108 & 91.560 & \cellcolor{pThreeFirst}96.336 & \cellcolor{pThreeSecond}93.953 \\
 & RE10K & AUC@15 & 1719/1719 & 81.368 & \cellcolor{pThreeThird}81.476 & 56.255 & 73.260 & \cellcolor{pThreeFirst}86.390 & \cellcolor{pThreeSecond}81.505 \\
 & RE10K & RRA@30 & 1719/1719 & \cellcolor{pThreeFirst}99.997 & \cellcolor{pThreeFirst}99.997 & 99.983 & 99.994 & 99.970 & \cellcolor{pThreeFirst}99.997 \\
 & RE10K & RTA@30 & 1719/1719 & 96.184 & \cellcolor{pThreeThird}96.530 & 91.778 & 95.660 & \cellcolor{pThreeFirst}98.366 & \cellcolor{pThreeSecond}96.963 \\
 & RE10K & AUC@30 & 1719/1719 & 88.159 & \cellcolor{pThreeThird}88.449 & 72.277 & 83.742 & \cellcolor{pThreeFirst}92.006 & \cellcolor{pThreeSecond}88.684 \\
\bottomrule\end{tabular}
\endgroup
\end{table*}

%% file: paper/table_s_fiord.tex
\begin{table}[!tbp]
\centering
\caption{\textbf{FIORD zero-shot comparison.} Indoor follows the original WiD3R sequences (3 scenes, 30 windows); Outdoor contains 4 scenes and 40 windows. $^{*}$ denotes calibrated-ray input. Bold marks the best result within each dataset or split, including ties.}
\label{tab:fiord}
\begingroup\scriptsize\setlength{\tabcolsep}{3pt}\renewcommand{\arraystretch}{1.15}
\resizebox{\columnwidth}{!}{%
\begin{tabular}{@{}lrrrrrr@{}}\toprule
Method & nATE$\downarrow$ & RPE-r$\downarrow$ ($^\circ$) & RRA@5/15/30$\uparrow$ (\%) & RTA@5/15/30$\uparrow$ (\%) & AUC@5/15/30$\uparrow$ (\%) & RayError$\downarrow$ ($^\circ$) \\\midrule
\multicolumn{7}{l}{\textbf{Indoor}} \\
WiD3R & 0.112 & 3.319 & 78.93 / 97.32 / \textbf{100.00} & 50.03 / 83.95 / 94.45 & 25.85 / 54.81 / 72.80 & 23.477 \\
GRACE & 0.034 & 1.167 & 94.58 / \textbf{100.00} / \textbf{100.00} & 85.35 / 96.86 / 98.33 & 59.01 / 82.16 / 90.02 & 8.215 \\
GRACE$^{*}$ & \textbf{0.018} & \textbf{1.049} & \textbf{98.86} / \textbf{100.00} / \textbf{100.00} & \textbf{95.92} / \textbf{98.39} / \textbf{98.80} & \textbf{70.34} / \textbf{88.66} / \textbf{93.66} & \textbf{---} \\
\midrule
\multicolumn{7}{l}{\textbf{Outdoor}} \\
WiD3R & 0.089 & 7.594 & 47.79 / 87.94 / 99.01 & 21.53 / 55.50 / 78.47 & 6.55 / 26.24 / 47.20 & 28.444 \\
GRACE & 0.025 & 1.296 & \textbf{98.28} / \textbf{100.00} / \textbf{100.00} & 80.88 / 94.66 / 96.68 & 54.82 / 78.72 / 87.36 & 9.901 \\
GRACE$^{*}$ & \textbf{0.019} & \textbf{1.170} & 96.98 / \textbf{100.00} / \textbf{100.00} & \textbf{89.58} / \textbf{96.34} / \textbf{97.48} & \textbf{59.52} / \textbf{83.09} / \textbf{90.02} & \textbf{---} \\
\bottomrule\end{tabular}}\endgroup
\end{table}

%% file: paper/table_s_erp_generalization.tex
\begin{table}[!tbp]
\centering
\caption{\textbf{Stanford2D3D and Matterport3D comparison.} All methods use the same rotation-stabilized inputs. $^{*}$ denotes calibrated-ray input. Bold marks the best result within each dataset or split, including ties. Matterport3D is ruled out from GRACE's training data}
\label{tab:erp_generalization}
\begingroup\scriptsize\setlength{\tabcolsep}{2.8pt}\renewcommand{\arraystretch}{1.15}
\resizebox{\columnwidth}{!}{%
\begin{tabular}{@{}lrrrrrrrrr@{}}\toprule
Method & ATE$\downarrow$ (m) & RPE-r$\downarrow$ ($^\circ$) & AUC@5/15/30$\uparrow$ (\%) & RayError$\downarrow$ ($^\circ$) & AbsRel$\downarrow$ & $\delta_1\uparrow$ (\%) & Acc.$\downarrow$ (m) & Comp.$\downarrow$ (m) & NC$\uparrow$ \\\midrule
\multicolumn{10}{l}{\textbf{Stanford2D3D}} \\
WiD3R & 0.698 & 1.285 & 76.89 / 88.38 / 91.83 & 0.589 & \textbf{0.0868} & \textbf{93.31} & 0.092 & 0.071 & 0.806 \\
GRACE & \textbf{0.352} & 0.147 & 83.33 / 92.47 / 95.41 & 0.501 & 0.0915 & 90.40 & 0.080 & \textbf{0.053} & \textbf{0.823} \\
GRACE$^{*}$ & 0.354 & \textbf{0.145} & \textbf{85.37 / 93.16 / 95.76} & \textbf{---} & 0.0915 & 90.44 & \textbf{0.079} & \textbf{0.053} & \textbf{0.823} \\
\midrule
\multicolumn{10}{l}{\textbf{Matterport3D}} \\
WiD3R & \textbf{0.203} & 1.169 & 80.09 / 90.76 / 94.75 & 0.543 & \textbf{0.0581} & \textbf{96.33} & \textbf{0.059} & \textbf{0.055} & \textbf{0.833} \\
GRACE & 0.409 & 0.069 & 82.42 / 89.18 / 91.61 & 0.463 & 0.0708 & 94.59 & 0.068 & 0.082 & 0.813 \\
GRACE$^{*}$ & 0.409 & \textbf{0.068} & \textbf{82.83 / 89.29 / 91.66} & \textbf{---} & 0.0709 & 94.54 & 0.068 & 0.082 & 0.815 \\
\bottomrule\end{tabular}}\endgroup
\end{table}

%% file: paper/table_s_erp_native_ft.tex
\begin{table}[!tbp]
\centering
\caption{\textbf{Fine-tuned ERP reconstruction in native orientations.} GRACE-FT is the fine-tuned model; $^{*}$ denotes calibrated-ray input, with ray-prediction error omitted. GRACE/WiD3R inputs are $896\times448$/$518\times336$; point maps share a $518\times336$ scoring grid. Bold marks the best values per dataset, including ties.}
\label{tab:erp_native_ft}
\begingroup\scriptsize\setlength{\tabcolsep}{2.8pt}\renewcommand{\arraystretch}{1.15}
\resizebox{\columnwidth}{!}{%
\begin{tabular}{@{}lrrrrrrrrr@{}}\toprule
Method & ATE$\downarrow$ (m) & RPE-r$\downarrow$ ($^\circ$) & AUC@5/15/30$\uparrow$ (\%) & RayError$\downarrow$ ($^\circ$) & AbsRel$\downarrow$ & $\delta_1\uparrow$ (\%) & Acc.$\downarrow$ (m) & Comp.$\downarrow$ (m) & NC$\uparrow$ \\\midrule
\multicolumn{10}{l}{\textbf{Stanford2D3D}} \\
WiD3R & 1.123 & 19.343 & \textbf{50.99} / 71.19 / 79.89 & 0.602 & 0.1849 & 79.81 & 0.205 & 0.175 & 0.729 \\
GRACE-FT & 0.582 & \textbf{9.248} & 50.97 / 76.22 / \textbf{84.24} & \textbf{0.340} & \textbf{0.0517} & 96.23 & 0.080 & 0.077 & \textbf{0.796} \\
GRACE-FT$^{*}$ & \textbf{0.578} & 9.320 & \textbf{50.99} / \textbf{76.24} / \textbf{84.24} & --- & 0.0519 & \textbf{96.24} & \textbf{0.079} & \textbf{0.076} & \textbf{0.796} \\
\midrule
\multicolumn{10}{l}{\textbf{Matterport3D}} \\
WiD3R & 0.566 & \textbf{11.473} & 61.37 / 76.52 / \textbf{83.33} & 0.542 & 0.0721 & 95.18 & 0.098 & \textbf{0.089} & \textbf{0.794} \\
GRACE-FT & \textbf{0.503} & 12.670 & 63.86 / 77.69 / 83.31 & \textbf{0.375} & 0.0557 & \textbf{96.17} & \textbf{0.085} & 0.108 & 0.791 \\
GRACE-FT$^{*}$ & \textbf{0.503} & 12.732 & \textbf{63.87} / \textbf{77.70} / 83.31 & --- & \textbf{0.0556} & \textbf{96.17} & \textbf{0.085} & 0.108 & 0.790 \\
\bottomrule\end{tabular}}\endgroup
\end{table}

%% file: paper/table_s_ablation_balanced.tex
\begin{table}[!tbp]
\centering
\caption{\textbf{Complete ablation results with equal indoor/outdoor weights.} Configuration identifiers follow Table~\ref{tab:ablation}; $^{*}$ denotes calibrated-ray input.}
\label{tab:ablation_full_balanced}
\begingroup\color{black}\scriptsize
\setlength{\tabcolsep}{3.5pt}\renewcommand{\arraystretch}{1.10}
\begin{tabular}{@{}lcccc@{}}\toprule
Config. & ATE $\downarrow$ & RPE-R $\downarrow$ & AbsRel $\downarrow$ & Ray $\downarrow$ \\
 & (m) & (${}^\circ$) & & (${}^\circ$) \\\midrule
\multicolumn{5}{@{}l}{\textbf{Fixed Pinhole}} \\
\textbf{A0(E+A+O)} & 0.222 & \textbf{2.611} & \textbf{0.096} & \textbf{6.972} \\
A1(E+O) & 0.237 & 2.701 & \textbf{0.096} & 7.243 \\
A2(E+A) & \textbf{0.165} & 2.682 & 0.098 & 7.050 \\
\cmidrule(lr){1-5}
\textbf{A0(E+A+O)}$^{*}$ & \textbf{0.217} & \textbf{2.552} & \textbf{0.094} & --- \\
A3(L+A+O)$^{*}$ & 0.227 & 2.635 & 0.099 & --- \\
\midrule
\multicolumn{5}{@{}l}{\textbf{Per-frame Pinhole}} \\
\textbf{A0(E+A+O)} & \textbf{0.194} & 4.275 & \textbf{0.082} & \textbf{7.013} \\
A1(E+O) & 0.295 & \textbf{3.940} & 0.090 & 7.214 \\
A2(E+A) & 0.238 & 4.948 & 0.084 & 7.070 \\
\cmidrule(lr){1-5}
\textbf{A0(E+A+O)}$^{*}$ & \textbf{0.182} & \textbf{4.103} & \textbf{0.080} & --- \\
A3(L+A+O)$^{*}$ & 0.210 & 4.161 & 0.084 & --- \\
\midrule
\multicolumn{5}{@{}l}{\textbf{Fisheye}} \\
\textbf{A0(E+A+O)} & \textbf{0.086} & \textbf{1.077} & \textbf{0.095} & \textbf{2.755} \\
A1(E+O) & 0.944 & 11.703 & 0.134 & 29.471 \\
A2(E+A) & 0.087 & 1.112 & 0.097 & 2.801 \\
\cmidrule(lr){1-5}
\textbf{A0(E+A+O)}$^{*}$ & \textbf{0.083} & \textbf{1.038} & \textbf{0.094} & --- \\
A3(L+A+O)$^{*}$ & 0.088 & 1.039 & 0.096 & --- \\
\midrule
\multicolumn{5}{@{}l}{\textbf{ERP}} \\
\textbf{A0(E+A+O)} & 0.080 & 0.108 & 0.084 & 1.481 \\
A1(E+O) & 0.073 & \textbf{0.082} & \textbf{0.082} & \textbf{1.290} \\
A2(E+A) & \textbf{0.071} & 0.105 & 0.087 & 1.532 \\
\cmidrule(lr){1-5}
\textbf{A0(E+A+O)}$^{*}$ & \textbf{0.079} & 0.107 & \textbf{0.084} & --- \\
A3(L+A+O)$^{*}$ & 0.082 & \textbf{0.105} & 0.085 & --- \\
\bottomrule\end{tabular}
\endgroup
\end{table}

%% file: paper/table_resolution_stability.tex
\begin{table*}[!t]
\centering
\caption{\textbf{Input-resolution stability on Holo360D.} Each cell lists results at $1\times/0.75\times/0.5\times$ the method's reference input size. PanoVGGT uses fixed ERP rays, so its ray-prediction errors are omitted. Bold marks the best value per setting and scale, including ties.}
\label{tab:resolution_stability}
\scriptsize\setlength{\tabcolsep}{1.5pt}\renewcommand{\arraystretch}{0.95}
\resizebox{\textwidth}{!}{%
\begin{tabular}{@{}lcccc@{\hspace{8pt}}cccc@{}}\toprule
 & \multicolumn{4}{c}{Indoor} & \multicolumn{4}{c}{Outdoor} \\
 & \multicolumn{4}{c}{$1\times\,/\,0.75\times\,/\,0.5\times$} & \multicolumn{4}{c}{$1\times\,/\,0.75\times\,/\,0.5\times$} \\
\cmidrule(lr){2-5}\cmidrule(l){6-9}
Method & ATE$\downarrow$ (m) & RPE-R$\downarrow$ (${}^\circ$) & AbsRel$\downarrow$ & Ray$\downarrow$ (${}^\circ$) & ATE$\downarrow$ (m) & RPE-R$\downarrow$ (${}^\circ$) & AbsRel$\downarrow$ & Ray$\downarrow$ (${}^\circ$) \\
\midrule
\multicolumn{9}{@{}l}{\textbf{ERP}} \\
WiD3R & 0.031/0.399/0.745 & 0.589/9.137/18.411 & 0.059/0.131/0.178 & 0.693/1.303/1.349 & 0.188/1.069/2.064 & 0.558/4.307/6.800 & 0.125/0.158/0.202 & 0.593/1.043/1.392 \\
PanoVGGT & 0.028/0.132/0.177 & 0.579/3.039/2.837 & 0.053/0.067/0.081 & --- & 0.145/0.320/0.440 & 0.399/1.090/1.149 & 0.125/0.141/0.150 & --- \\
GRACE & \textbf{0.019}/\textbf{0.020}/\textbf{0.022} & \textbf{0.028}/\textbf{0.029}/\textbf{0.035} & \textbf{0.051}/\textbf{0.052}/\textbf{0.056} & \textbf{0.259}/\textbf{0.332}/\textbf{0.226} & \textbf{0.093}/\textbf{0.091}/\textbf{0.111} & \textbf{0.035}/\textbf{0.035}/\textbf{0.041} & \textbf{0.104}/\textbf{0.105}/\textbf{0.109} & \textbf{0.113}/\textbf{0.428}/\textbf{0.291} \\
\midrule
\multicolumn{9}{@{}l}{\textbf{Fisheye}} \\
WiD3R & 0.143/0.174/0.217 & 3.900/5.208/8.958 & 0.081/0.097/0.134 & 8.055/7.402/7.365 & 0.680/0.678/0.781 & 5.175/6.182/8.861 & 0.171/0.191/0.232 & 9.936/9.720/9.003 \\
GRACE & \textbf{0.049}/\textbf{0.052}/\textbf{0.068} & \textbf{1.220}/\textbf{1.302}/\textbf{1.543} & \textbf{0.051}/\textbf{0.051}/\textbf{0.055} & \textbf{3.272}/\textbf{3.011}/\textbf{3.230} & \textbf{0.106}/\textbf{0.116}/\textbf{0.146} & \textbf{0.777}/\textbf{0.891}/\textbf{1.176} & \textbf{0.146}/\textbf{0.148}/\textbf{0.147} & \textbf{1.854}/\textbf{2.319}/\textbf{2.905} \\
\midrule
\multicolumn{9}{@{}l}{\textbf{Fixed Pinhole}} \\
WiD3R & 0.280/0.304/0.335 & 7.743/9.161/10.072 & 0.109/0.113/0.128 & 11.187/10.573/10.321 & 1.002/1.136/1.255 & 7.068/8.561/8.003 & 0.147/0.152/0.175 & 11.986/11.432/11.072 \\
GRACE & \textbf{0.109}/\textbf{0.123}/\textbf{0.137} & \textbf{2.609}/\textbf{2.783}/\textbf{2.937} & \textbf{0.081}/\textbf{0.084}/\textbf{0.086} & \textbf{7.764}/\textbf{8.469}/\textbf{8.655} & \textbf{0.282}/\textbf{0.185}/\textbf{0.324} & \textbf{2.326}/\textbf{2.320}/\textbf{2.547} & \textbf{0.093}/\textbf{0.096}/\textbf{0.103} & \textbf{6.045}/\textbf{5.547}/\textbf{5.830} \\
\midrule
\multicolumn{9}{@{}l}{\textbf{Per-frame Pinhole}} \\
WiD3R & 0.683/0.653/0.593 & 13.047/14.131/12.865 & 0.138/0.141/0.155 & 11.428/11.436/11.261 & 1.909/2.059/1.978 & 15.410/16.848/13.687 & 0.155/0.160/0.180 & 11.742/11.678/11.426 \\
GRACE & \textbf{0.125}/\textbf{0.127}/\textbf{0.142} & \textbf{4.060}/\textbf{3.978}/\textbf{4.143} & \textbf{0.072}/\textbf{0.074}/\textbf{0.078} & \textbf{6.890}/\textbf{7.318}/\textbf{7.417} & \textbf{0.257}/\textbf{0.266}/\textbf{0.292} & \textbf{3.710}/\textbf{3.754}/\textbf{3.936} & \textbf{0.077}/\textbf{0.080}/\textbf{0.087} & \textbf{6.246}/\textbf{6.055}/\textbf{6.174} \\
\bottomrule\end{tabular}}
\end{table*}